\pdfoutput=1
\documentclass{ieeetj}
\usepackage{cite}
\usepackage{amsmath,amssymb,amsfonts}
\usepackage{algorithmic}
\usepackage{graphicx,color}
\usepackage{textcomp}
\usepackage{array,tabularx,booktabs}
\usepackage{xcolor}
\usepackage{hyperref}
\hypersetup{hidelinks=true}
\usepackage{algorithm,algorithmic}
\def\BibTeX{{\rm B\kern-.05em{\sc i\kern-.025em b}\kern-.08em
    T\kern-.1667em\lower.7ex\hbox{E}\kern-.125emX}}
\AtBeginDocument{\definecolor{tmlcncolor}{cmyk}{0.93,0.59,0.15,0.02}\definecolor{NavyBlue}{RGB}{0,86,125}}

\def\OJlogo{}
\def\seclogo{}

\def\authorrefmark#1{\ensuremath{^{\textbf{#1}}}}

\makeatletter\def\receivedfont#1\par{}\makeatother

\begin{document}

\markboth{Autonomous Aerial Man-Overboard Search Operations}{Angelis {et al.}}

\title{Autonomous Aerial Man-Overboard Search Operations}

\author{Dimosthenis Angelis\authorrefmark{1}, Member, IEEE, Evangelos Boukas\authorrefmark{1}, Senior Member, IEEE}
\affil{Department of Electrical and Photonics Engineering, Technical University of Denmark, 2800 Kgs. Lyngby, Denmark}
\corresp{Corresponding author: Dimosthenis Angelis (email: diang@dtu.dk).}

\begin{abstract}
In man-overboard incidents, rapidly locating the person in the water is critical, as delays can reduce the victim's chances of survival. This paper presents an autonomous Unmanned Aerial Vehicle (UAV) system for short-horizon man-overboard search. The system integrates person-in-water drift prediction, probabilistic search planning, real-time visual detection, and autonomous target validation into a unified framework. Using the incident time and position, together with local weather conditions, the system predicts a probable search area and maintains a spatial probability distribution of the victim's location. This distribution is continuously updated based on the onboard visual observations, incorporating both positive and negative detections. Unlike approaches relying on predefined search regions, offline detection, or operator-assisted confirmation, the proposed system continuously adapts its search using onboard observations and performs all computations without external processing. The developed UAV platform was used to create a publicly available maritime dataset comprising 7,116 synchronized RGB, near-infrared, and thermal-infrared image triplets, with annotations of human surrogates and boats. This dataset was used to train the person-in-water detector that is deployed on the UAV platform. The system is evaluated using a mannequin in six maritime field experiments, totaling 68.4 minutes of autonomous search operations and 27.67 km of flight. The mannequin was successfully detected in all six experiments and autonomously validated in all five experiments where validation was enabled, achieving a validation precision of 95.2\% and a median geolocation error of 1.5 m. These results demonstrate the feasibility of fully autonomous, observation-driven UAV search in real maritime environments.
\end{abstract}


\maketitle

\section{INTRODUCTION}
\label{sec:introduction}
\IEEEPARstart{M}{aritime} safety is a critical concern across commercial, transport, fishing, and recreational maritime activities, especially in incidents involving people falling overboard from vessels. Despite the already established Search and Rescue (SAR) procedures, man-overboard (MOB) incidents continue to result in fatalities. The UK Maritime Accident Investigation Branch (MAIB) reported $308$ MOB incidents between $2015$ and $2023$, of which approximately $40\%$ resulted in fatalities \cite{maib2023mob}. Similarly, \cite{case2018fatal} documented $204$ fatal MOB incidents in the USA commercial fishing industry between 2000 and 2016. Furthermore, the United States Coast Guard reported $239$ incidents in recreational boating activities in 2024 that resulted in $138$ fatalities \cite{uscg2025boating}. These statistics demonstrate the substantial mortality associated with MOB incidents across multiple maritime sectors.

The high percentage of fatalities associated with MOB incidents highlights the limitations of existing SAR procedures in ensuring reliable recovery. \cite{maib2023mob} found that individuals immersed in cold water became unresponsive in less than $11$ minutes on average, highlighting the importance of fast detection and recovery. The use of Unmanned Aerial Vehicles (UAVs) for SAR operations has shown promising potential \cite{waharte2010uav, polka2017uav}. UAVs provide rapid deployment capabilities and enable efficient coverage of large search areas where a person-in-water (PIW) may be located. Furthermore, their elevated vantage point facilitates the use of onboard cameras to identify victims. However, a major limitation of UAVs remains the limited flight endurance due to energy constraints. 

\begin{figure}[t]
        \centering
        \includegraphics[width=\columnwidth]{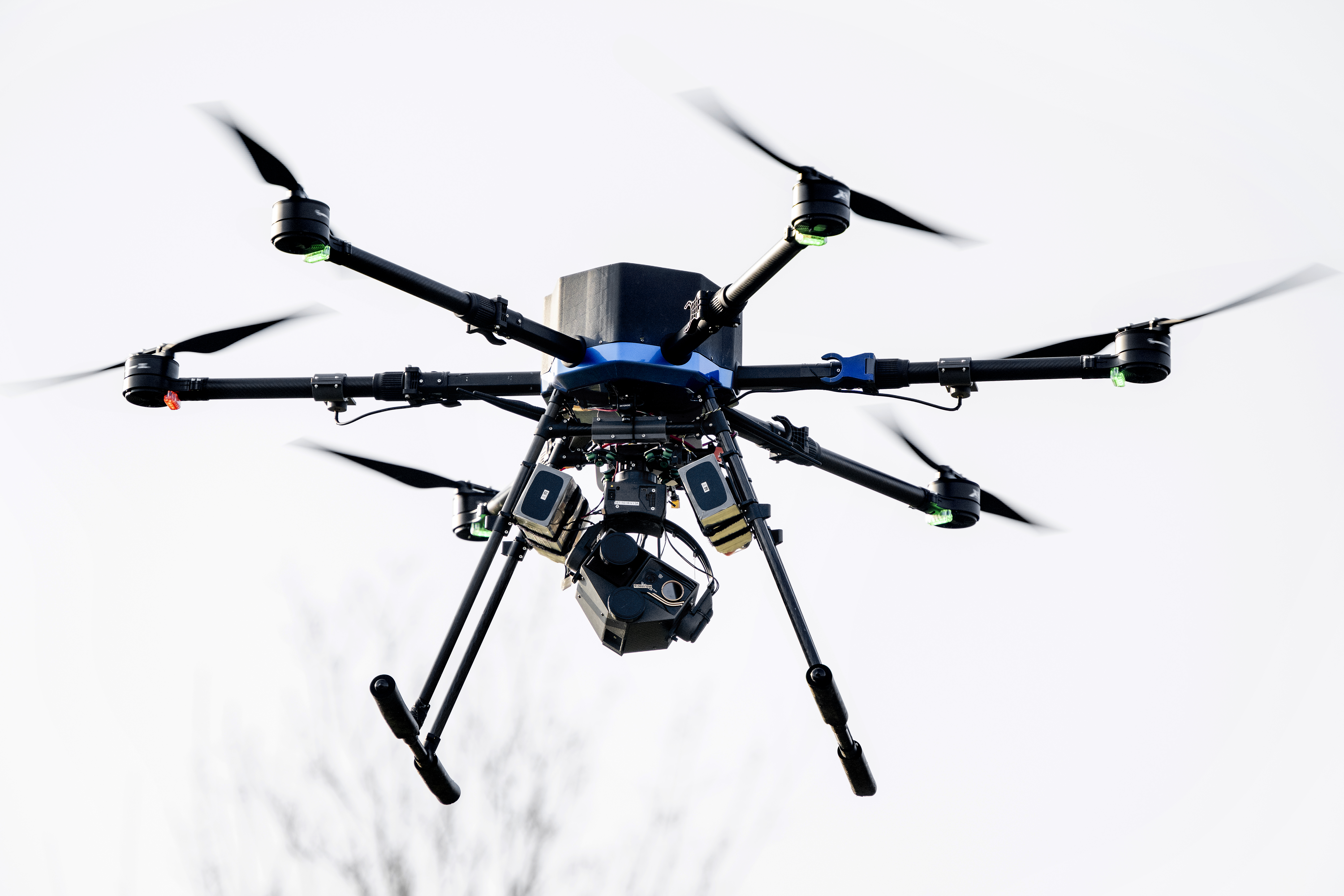}
        \caption{Fully autonomous hexarotor used for man-overboard search and rescue missions.}
        \label{fig:hexarotor}
    \end{figure}

In this work, we present an autonomous UAV-based SAR system designed for the rapid detection of MOB victims in the early stages following an incident. The system assumes that a falling person is identified by vessel-mounted cameras, as proposed in~\cite{Kim2021}, providing the initial position and time of the incident. Using this information, together with local wind and sea current conditions, the UAV estimates the probable area of containment and maintains a spatial probability distribution that represents the estimated location of the PIW. This distribution is used by the path planner to prioritize regions with a higher probability of containing the victim. During the search, onboard object detection models identify potential PIWs, and the resulting observations are used to continuously update the spatial belief. When the probability associated with a region exceeds a predefined threshold, the UAV initiates a validation procedure to determine whether the detected target corresponds to a PIW. Following successful validation, the envisioned system will deploy a self-inflating life jacket equipped with a Global Navigation Satellite System (GNSS) device, providing flotation support and enabling rescue vessels to navigate directly to the victim without an additional search. In this work, the autonomous pipeline up to and including target validation is implemented and evaluated through real-world field experiments, using the UAV in Figure~\ref{fig:hexarotor}. 

To the best of our knowledge, this work presents the first \textit{field-validated, fully autonomous UAV system for short-horizon MOB search that integrates drift-based target localization, dynamically updated probabilistic search planning, real-time visual detection, and autonomous target validation onboard a UAV}. Unlike previous approaches that evaluate these capabilities independently or rely on offline detection, predefined search regions, or operator-assisted confirmation, the proposed system integrates them into a closed-loop search pipeline and evaluates their combined performance in real maritime experiments. The contributions of this paper are as follows: 
\begin{enumerate}
    \item We introduce a publicly available\footnote{Dataset URL: \url{https://github.com/DTU-IPL/mob-dataset}}, annotated maritime dataset comprising 7{,}116 synchronized RGB, near-infrared (NIR), and thermal infrared (TIR) image triplets collected during real-world UAV flights.
    \item We propose an online probabilistic search framework that combines drift-based search area prediction, a spatial belief that incorporates both positive and negative detections, and an adaptive probabilistic path planning method.
    \item We develop a fully autonomous UAV system that integrates the proposed search framework with real-time PIW detection and autonomous target validation, enabling end-to-end search missions without operator intervention after initialization.
    \item We evaluate the complete autonomous search pipeline through six maritime field experiments, totaling 68.4 minutes of autonomous search operations and 27.67 km of flight, demonstrating successful target detection in all of them.
\end{enumerate}

The rest of the article is organized as follows. Section~\ref{sec:relatedWork} introduces UAV systems for maritime search and rescue. Section~\ref{sec:system_overview} summarizes the implemented system and its components. Sections~\ref{sec:drift-modeling}--\ref{sec:path_planning} describe the individual methods that are utilized and their fundamentals. Sections~\ref{sec:expedition1} and~\ref{sec:expedition2} present the experiments and their results. To conclude, Section~\ref{sec:discussion} discusses the results and limitations of the implemented system, followed by Section~\ref{sec:conclusions} with our conclusions. 

\section{RELATED WORK: UAV SYSTEMS FOR MARITIME SEARCH AND RESCUE}
\label{sec:relatedWork}

UAVs have been investigated for several stages of maritime SAR, including locating people in water, supporting surface rescue vehicles, and delivering flotation devices. Li et~al.~\cite{li_survey_2023} reviewed maritime unmanned search across aerial, surface, underwater, and heterogeneous platforms, highlighting the integration of sensing, communication, guidance, and control. For MOB applications, the capabilities demonstrated by a system depend on the information available at deployment, the mission stages that have been automated, and the role of the operator during the missions. 

Early experimental studies established the potential of UAV assistance to reduce the time required to provide a flotation device to a PIW. B\"ackman et~al.~\cite{backman2018flotation} investigated the aerial delivery of self-inflating life buoys for nearshore SAR missions, while Seguin et~al.~\cite{seguin2018drowning} evaluated UAV-assisted flotation device delivery under different sea conditions. Both studies reported faster delivery of flotation devices, supporting the use of UAVs for maritime SAR operations. 

Lygouras et~al.~\cite{lygouras2018rolfer} developed ROLFER, an autonomous UAV system for assisting PIWs. The system uses a wearable device that a PIW can use to send a distress signal and their location to a UAV, which in turn travels to the reported position. In later work~\cite{lygouras2019embedded}, the authors integrated a PIW detector into the UAV system that helps guide the UAV during its final approach to the victim. The PIW detection component was tested in real flights. In contrast to our system, both works rely on location information provided by the wearable device and do not address the initial search for a PIW whose location is unknown.

Cooperative UAV and unmanned surface vehicle (USV) systems have also been investigated, with a UAV providing observations to guide a USV during a rescue mission. Mendon\c{c}a et~al.~\cite{mendonca2016cooperative} developed a system in which a UAV identifies potential survivors and transmits their locations to a USV, which then approaches the reported position and collects thermal imagery for survivor confirmation by an operator. The authors demonstrated this sequence in a maritime field trial, with safety operators aboard the USV. Xiao et~al.~\cite{xiao2017visual} used UAV visual observations to guide a USV toward a target location. They demonstrated successful navigation in sea, lake, and pond trials, with destination selection and visual-tracker initialization performed by an operator. In comparison, our developed system is fully autonomous and only needs an incident report containing the location and time of an MOB incident, and the weather conditions in the area. 

For vessel-related MOB incidents, Feraru et~al.~\cite{feraru2020mob} proposed a shipborne UAV system that combines drift estimation, search area coverage, and thermal person detection. The system uses the reported incident location together with weather information to estimate the area in which the MOB victim may be located. The search strategy was evaluated in simulation, while the thermal detection component was evaluated using real imagery, with candidate detections still requiring confirmation by an operator. In later work, Angelis et~al.~\cite{angelis2024design} developed a custom hexarotor equipped with RGB, NIR, TIR, and LiDAR sensors for autonomous MOB search. The platform was tested in preliminary sea trials and demonstrated reliable operation in maritime environments. These experiments validated the UAV platform and sensor setup, but did not demonstrate a complete autonomous SAR operation. 

Zhang et~al.~\cite{zhang_autonomous_2025} proposed a multi-UAV search-planning approach that uses a drift model to estimate the probable location of a PIW and then assigns search areas and paths to multiple UAVs while considering their endurance. The approach was evaluated entirely in simulation, with the target probability map kept fixed during the search. Angelis and Boukas~\cite{angelis2027dynamic} developed a dynamic search approach in which the estimated search region changes over time as the PIW drifts. They compared several search strategies under different launch delays and detection probabilities. Both works focus on UAV search planning and were evaluated in simulation rather than through real UAV search missions.

Ivi\'{c} et~al.~\cite{ivic2026valun} developed an adaptive maritime search framework that combines real-time surface flow reconstruction, probabilistic search planning, and multi-UAV coordination. Their system updates the target probability distribution based on predicted drift and the regions covered by the UAVs, while object detection is performed offline using recorded imagery. In contrast, our system incorporates onboard visual detections directly into the spatial belief during flight, enabling closed-loop search planning and autonomous target validation without relying on ground-based processing.

Ngo et~al.~\cite{ngo2026tracking} developed a UAV system that uses onboard RGB and thermal cameras to detect and track PIWs while adapting the UAV motion during the mission. The system was tested in coastal trials with swimmers and staged distress scenarios where the UAV could adjust its altitude and return to its planned search route after tracking a target. Target selection and authorization were still performed by an operator. Anastasiou et~al.~\cite{anastasiou2026framework} developed a search approach that adapts the UAV altitude and trajectory based on the expected detection performance. The system was tested over water using buoy targets, while the comparative evaluation of the search strategy was carried out in simulation. In contrast, our system combines drift-based search area prediction with a dynamically updated spatial belief to autonomously search for a PIW of unknown current location, with probability-guided path planning and target validation performed entirely onboard.

\section{SYSTEM OVERVIEW}
\label{sec:system_overview}
This section describes the overall system used for MOB SAR. A mission starts when the bridge of the vessel reports that a person has fallen overboard. The UAV starts the mission by using the incident position and the weather conditions of the region to predict how the probable area of containment evolves over time. Based on the predicted area of containment, the UAV plans a search path that prioritizes regions with a higher probability of containing the missing person. During the mission, the UAV replans based on the detections of the onboard detection model. When the UAV assumes that it has detected the missing person, it hovers over them to verify that the target is a person and not environmental clutter, such as trash or fish. After successful target validation, the UAV initiates its return-to-land (RTL) procedure. The deployment of a GNSS-equipped flotation device is planned for future integration.
    
\begin{figure}[t]
    \centering
    \includegraphics[width=\columnwidth]{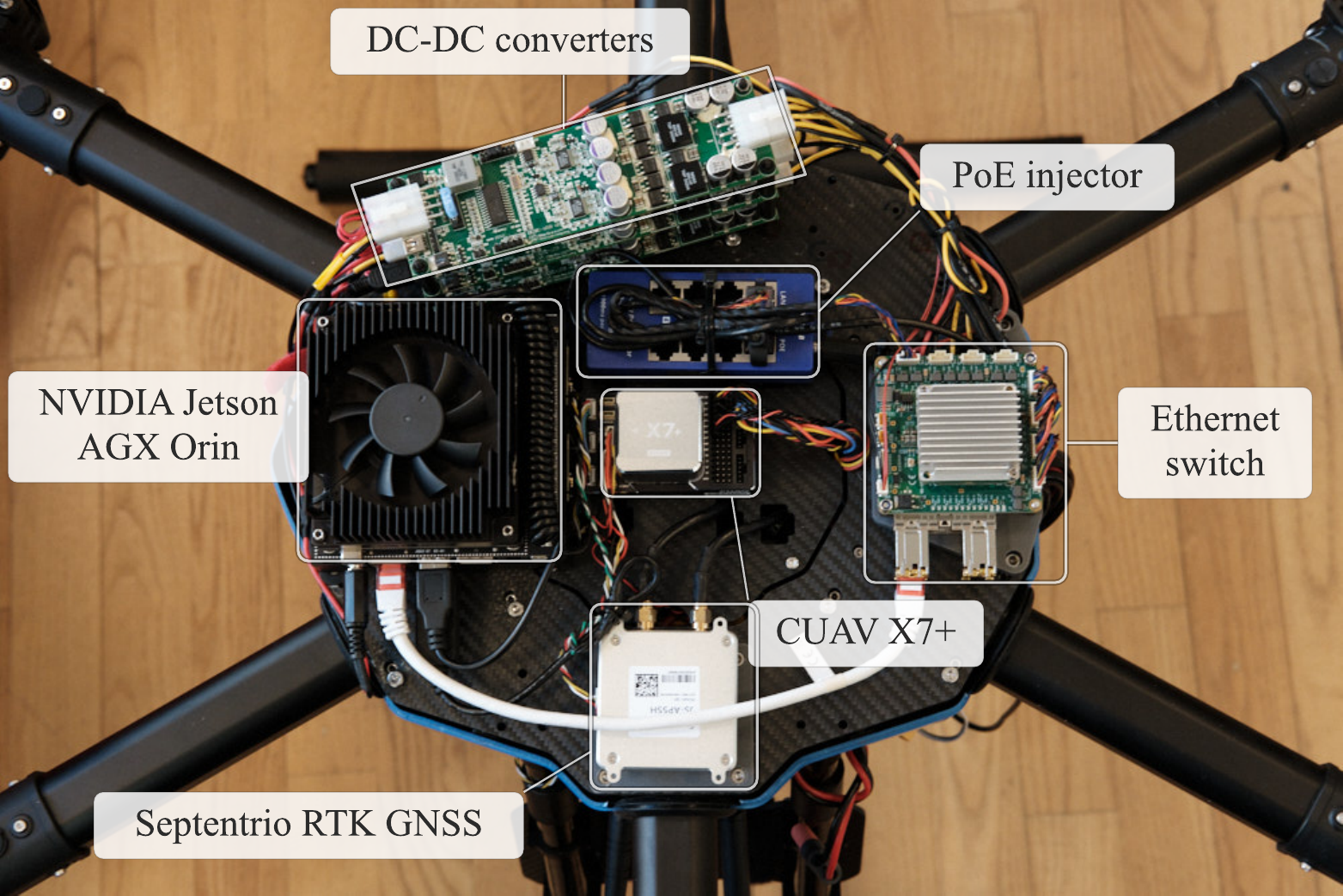}
    \caption{Onboard electronics of the hexarotor, showing the NVIDIA Jetson AGX Orin companion computer, CUAV X7+ flight controller, Septentrio RTK GNSS receiver, Ethernet switch, PoE injector, and DC-DC converters.}
    \label{fig:drone-components}
\end{figure}

    \subsection{Hardware platform}
    \label{sec:hardware-platform}

    The hexarotor used in the experiments of this paper is shown in Figure~\ref{fig:hexarotor}. It is based on a commercially available UAV frame, adapted for MOB SAR operations. The platform features a waterproof enclosure, folding carbon-fiber arms, and extended landing gear. It weighs 24.9~kg, spans 2.4~m from propeller tip to propeller tip, and is 0.8~m tall. Its six brushless motors provide a combined maximum thrust of 90~kg, resulting in a thrust-to-weight ratio of 3:1 at the maximum takeoff mass of 30~kg. The UAV is powered by two 23{,}000~mAh, 22.2~V (6S1P) LiPo batteries connected in series, providing an estimated maximum flight time of 30~minutes.

    The main onboard electronics are shown in Figure~\ref{fig:drone-components}. The hexarotor is controlled by a CUAV X7+ flight controller running ArduPilot~\cite{ArduPilotSoftware}. Position and heading are provided by a dual-antenna Real-Time Kinematic (RTK) GNSS system, with a baseline of 1~m between the antennas. Position accuracy can be improved using RTK corrections received through NTRIP when available. Communication with the ground control station (GCS) is established through an RFD868x-EU v2 radio modem operating in the 868~MHz frequency band. The main onboard computer is an NVIDIA Jetson AGX Orin with 64~GB of memory, connected to the flight controller through a MAVLink serial link. It handles all onboard processing, as described in Section~\ref{sec:system_overview}-\ref{sec:software-architecture}.

    The detection sensor suite comprises an RGB, an NIR, and a TIR camera, housed in a custom, programmable 3-axis stabilized gimbal. The RGB and NIR cameras operate at a resolution of 1920$\times$1440, while the TIR camera operates at 640$\times$480. All three cameras acquire images at $30$~Hz, with their streams synchronized using software timestamps. The multimodal sensor configuration is intended to support the detection of both living and deceased people in the water under different illumination conditions encountered during daytime and nighttime operations. The gimbal can either hold a downward-facing camera orientation or a fixed orientation relative to the UAV body (Expedition~2), with the camera optical axes aligned with the negative body $z$-axis.

    \subsection{Software architecture}
    \label{sec:software-architecture}

    The onboard software integrates six main components: a drift predictor that estimates the likely position of the PIW, a probabilistic belief that represents the uncertainty in the PIW position, a detector that processes camera images, an observation model that incorporates detection results into the belief, a search planner that determines the UAV's trajectory, and a decision node that determines when a PIW has been found. These components operate concurrently at different frequencies, as shown in Table~\ref{tab:component-frequencies}, using information from the incident report, the onboard cameras, and the UAV's estimated pose.

    \begin{table}[t]
        \centering
        \caption{Timescales of the onboard processing loops.}
        \label{tab:component-frequencies}
        \begin{tabular}{ll}
            \hline
            \textbf{Process} & \textbf{Rate} \\
            \hline
            Detection and association & 30 Hz  \\
            Searched-area update & 10 Hz \\
            Drift prediction & 1 Hz \\
            Belief update & 1 Hz \\
            Find test & 1 Hz \\
            Sequential test (validation) & 1 Hz \\
            Path replanning & Upon path completion \\
            \hline
        \end{tabular}
    \end{table}

\begin{figure*}[t]
        \centering
        \begin{minipage}[t]{0.59\textwidth}
            \centering
            \includegraphics[width=\linewidth]{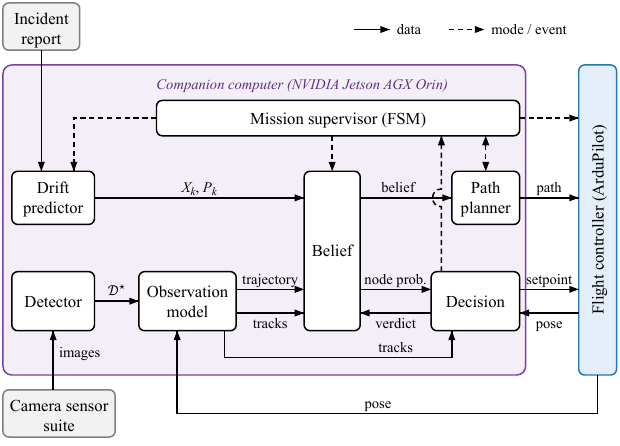}
            \caption{Overview of the onboard software architecture and information flow between the system components. The companion computer executes the autonomous search functions, while the flight controller handles vehicle control and state estimation. Solid arrows represent data exchange, and dashed arrows indicate mission modes and events.}
            \label{fig:system-overview}
        \end{minipage}%
        \hfill
        \begin{minipage}[t]{0.39\textwidth}
            \centering
            \includegraphics[width=\linewidth]{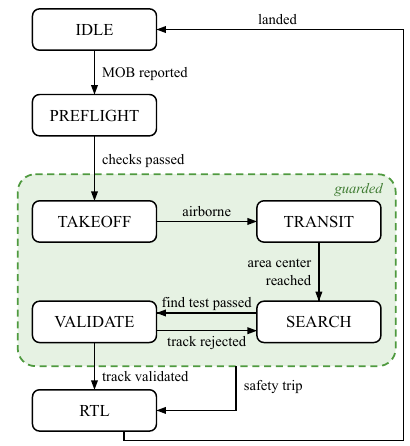}
            \caption{Finite State Machine supervising the autonomous search mission. Transitions are triggered by mission events, search decisions, and safety conditions. The green shaded area indicates guarded states, from which a safety violation triggers the RTL procedure.}
            \label{fig:fsm}
        \end{minipage}
    \end{figure*}

    Figure~\ref{fig:system-overview} shows the system architecture and the information flow between its components. The architecture separates high-level mission autonomy from low-level flight control. The companion computer executes all search-related autonomy components and communicates with the ArduPilot flight controller through MAVLink~\cite{Koubaa2019MAVLink}, without directly actuating the UAV. The flight controller is responsible for vehicle state estimation, low-level control, and safety-critical functions. Once initiated, the mission is executed entirely onboard, without requiring a communication link to the ground control station.

    \subsection{Information flow}
    The belief representation on the probable area of containment of a PIW is driven by the drift prediction, the planning, the observation model, and the decision modules.

    The drift predictor is initialized from the incident report, fast-forwarded from the time of the incident to the present, and then calculated at 1~Hz in real-time. It outputs the mean $X_{k}$ and covariance $P_{k}$ of the predicted PIW position to the belief node. This node never receives any other information other than the initial incident report. 

    The cameras deliver frames at 30~Hz, but the belief is updated at 1~Hz. The observation model uses the poses of the UAV to place the detections from the detector on the sea surface, based on the projected field of view of the cameras. The projected detections are associated over time into tracks. At the end of each interval, the belief receives one update for the area that was searched without any detections, and then one update per confirmed track. Updating once per interval, instead of once per frame, reduces the influence of temporally correlated detections. Track observations in consecutive intervals are treated as conditionally independent as a modeling approximation. 

    The path planner utilizes the current belief to replan every time a path is completed. Between replanning, the path drifts together with the belief, based on the drift predictor output. The path is interrupted only when the node with the highest probability passes a threshold. The UAV inspects the node with the highest probability and follows the track of the area, if it detects any. The node probability continues to increase or decrease based on the observation model and the track is either accepted or rejected. A rejected track removes the evidence of the track and the search is resumed. This way, a false initial find costs flight time but no information. 

    The decision module determines when the UAV should transition from searching to validating a potential PIW, and whether a track is accepted. When the maximum posterior probability of a belief cell exceeds the predefined threshold of 0.5, the search is interrupted and the UAV enters the validation state, hovering above the corresponding target track. During validation, a separate sequential test accumulates evidence for the selected track at 1~Hz. The track is accepted only when its individual validation probability independently exceeds the same threshold of 0.5, after which the mission supervisor initiates RTL. If the track is rejected, its accumulated evidence is removed from the belief and the UAV resumes searching.

    \subsection{Mission supervision}
    The mission is supervised by the finite-state machine (FSM) shown in Figure~\ref{fig:fsm}, whose states follow the phases of the mission: preflight, take-off, transit, search, validate, RTL. The states in the green box are guarded, meaning that a hard safety function would trigger immediately the RTL mode of the UAV. The FSM was chosen over a behavior tree since the mission is short, with ordered phases. By choosing the FSM, the experimental behavior is attributed to the search method rather than the decision layer. 

    During the preflight mode, the mission supervisor waits for the autopilot preflight checks to complete. Upon completion, information from the incident report is passed to the companion computer, which calculates the drift prediction area. During transit mode, the UAV climbs to the search height and transitions to the center of the predicted area, which it follows as it drifts. The search mode is initiated when the UAV reaches the center of the predicted area. The vehicle alternates between the search and validation modes, until a detection is validated. At a successful validation or a hard safety function violation, RTL is triggered and the UAV returns to home. 

\section{MAN-OVERBOARD DRIFT MODELING}
\label{sec:drift-modeling}
The motion of an object in water is determined by the wind, currents and waves in the drifting area. The drifting velocity of a passively-floating object in water is defined as: 

\begin{equation}
    V = V_{C} + V_{L} + V_{W}, 
\end{equation}
where $V_{C}$, $V_{L}$ and $V_{W}$ are the current-, wind- and wave-induced drifts, respectively. In the case of a PIW, the wave induced drift is disregarded due to the small size of humans \cite{B:leeway4}.

    \subsection{The Leeway model}
    \label{sec:leeway}
    The Leeway model \cite{B:leeway1,B:leeway2,B:leeway3} utilizes the wind speed and direction at a reference height of 10~m above sea level, to estimate the wind-induced drift of a free-floating object in water. Allen and Plourde \cite{AllenPlourde1999} observed an almost linear relationship between the wind speed vector, and the downwind and crosswind leeway components. The downwind and crosswind leeway components are formulated as: 

    \begin{equation}
    L_d = a_d W_{10} + b_d + \epsilon_d,
    \label{B:eq:downwind_leeway}
    \end{equation}

    \begin{equation}
    L_{c}^{\pm} = a_{c}^{\pm} W_{10} + b_{c}^{\pm} + \epsilon_c^{\pm},
    \label{B:eq:crosswind_leeway1}
    \end{equation}
    where $L_{d}, L_{c}$ are the downwind and crosswind leeway components, $W_{10}$ is the wind speed at the 10~m reference height, $a_{d}, a_{c}$ are the downwind and crosswind slopes, $b_{d}, b_{c}$ are the downwind and crosswind intercepts for the unconstrained linear regression, and $\epsilon_{d}, \epsilon_{c}$ are the regression errors. To describe the uncertainty in field experiments, the slopes and offsets were adjusted by adding a perturbation term \cite{B:leeway3,B:leeway9}:

    \begin{equation}
        L_d = (a_d + \frac{\epsilon_d}{20}) W_{10} + (b_d + \frac{\epsilon_d}{2}),
        \label{B:eq:downwind_leeway_with_perturbation}
    \end{equation}
    where $\epsilon_d = S_{yx} \cdot \text{norm}$, norm is a random number that follows a normal distribution $\mathcal{N} (0, 1)$, and $S_{yx}$ is the standard error term of the linear regression of the leeway components versus 10~m wind speed. The leeway slopes, intercepts and standard deviations follow the parametrization of~\cite{dagestad_opendrift_2018}. The parameters are summarized in Table~\ref{tab:leeway_parameters}. 

    \begin{table}[t]
        \centering
        \caption{Leeway parameters for a person-in-water.}
        \label{tab:leeway_parameters}
        \begin{tabular}{lccc}
            \hline
            \textbf{Direction} &
            \textbf{Slope $a$ (\%)} &
            \textbf{Intercept $b$ (m/s)} &
            \textbf{$S_{yx}$ (m/s)} \\
            \hline
            Downwind   & 0.96 & 0.0 &  0.12 \\
            Crosswind  & 0.54 & 0.0 &  0.094\\
            \hline
        \end{tabular}
    \end{table}

    A free-floating object in the water can move with either positive or negative crosswind component. This is affected by the shape of the object and the wind incidence angle. The change between positive and negative crosswind components is called jibing frequency. The jibing frequency of a PIW is $50\%$ \cite{B:leeway2}.

    \subsection{Extended Kalman Filter-based tracking of man-overboard person}
    \label{sec:ekf}

    Angelis and Boukas~\cite{angelis2027dynamic} utilized the Leeway model to propose an Extended Kalman Filter-based (EKF) approach to estimate the position of a PIW, under the assumption that the wind and current speed and direction, follow normal distributions.
    
    The wind speed is defined as $V_w \sim \mathcal{N}(\mu_{V_w}, \sigma^2_{V_w})$ with direction $\theta_w \sim \mathcal{N}(\mu_{\theta_w}, \sigma^2_{\theta_w})$, and the current speed as $V_C \sim \mathcal{N}(\mu_{V_c}, \sigma^2_{V_c})$ with direction $\theta_c \sim \mathcal{N}(\mu_{\theta_c}, \sigma^2_{\theta_c})$. By propagating these distributions through Eq.~\eqref{B:eq:downwind_leeway_with_perturbation}, the downwind and crosswind leeway distributions are calculated as:

    \begin{equation}
        \begin{aligned}
            L_d            & \sim \mathcal{N}\!\left(\mu_{L_d}, \sigma^2_{L_d}\right), \\
            \mu_{L_d}      & = a_d \mu_{V_w} + b_d,                                    \\
            \sigma^2_{L_d} & = a_d^2 \sigma^2_{V_w}
            + \frac{S_{yx,d}^2}{400}
            \left[(10 + \mu_{V_w})^2 + \sigma^2_{V_w}\right],
        \end{aligned}
    \end{equation}
    \begin{equation}
        \begin{aligned}
            L_c            & \sim \mathcal{N}\!\left(\mu_{L_c}, \sigma^2_{L_c}\right), \\
            \mu_{L_c}      & = a_c \mu_{V_w} + b_c,                                    \\
            \sigma^2_{L_c} & = a_c^2 \sigma^2_{V_w}
            + \frac{S_{yx,c}^2}{400}
            \left[(10 + \mu_{V_w})^2 + \sigma^2_{V_w}\right].
        \end{aligned}
    \end{equation}

    \begin{figure*}[!t]
        \normalsize
        \begin{equation*}
            \mathbf{F}_k^{+} =
            \begin{bmatrix}
                1 & 0 & e_c \sin\theta_c\,dt & e_w \sin\theta_w\,dt & -e_w \cos\theta_w\,dt & e_c V_c \cos\theta_c\,dt  & e_w (V_{lc}\sin\theta_w + V_{ld}\cos\theta_w)\,dt  \\
                0 & 1 & e_c \cos\theta_c\,dt & e_w \cos\theta_w\,dt & e_w \sin\theta_w\,dt  & -e_c V_c \sin\theta_c\,dt & e_w (-V_{ld}\sin\theta_w + V_{lc}\cos\theta_w)\,dt \\
                0 & 0 & 1                    & 0                    & 0                     & 0                         & 0                                                   \\
                0 & 0 & 0                    & 1                    & 0                     & 0                         & 0                                                   \\
                0 & 0 & 0                    & 0                    & 1                     & 0                         & 0                                                   \\
                0 & 0 & 0                    & 0                    & 0                     & 1                         & 0                                                   \\
                0 & 0 & 0                    & 0                    & 0                     & 0                         & 1
            \end{bmatrix}
            \tag{\ref*{B:eq:F_jacobian_plus_full}}
        \end{equation*}
        \begin{equation*}
            \mathbf{F}_k^{-} =
            \begin{bmatrix}
                1 & 0 & e_c \sin\theta_c\,dt & e_w \sin\theta_w\,dt & e_w \cos\theta_w\,dt  & e_c V_c \cos\theta_c\,dt  & e_w (-V_{lc}\sin\theta_w + V_{ld}\cos\theta_w)\,dt \\
                0 & 1 & e_c \cos\theta_c\,dt & e_w \cos\theta_w\,dt & -e_w \sin\theta_w\,dt & -e_c V_c \sin\theta_c\,dt & e_w (-V_{ld}\sin\theta_w - V_{lc}\cos\theta_w)\,dt \\
                0 & 0 & 1                    & 0                    & 0                     & 0                         & 0                                                   \\
                0 & 0 & 0                    & 1                    & 0                     & 0                         & 0                                                   \\
                0 & 0 & 0                    & 0                    & 1                     & 0                         & 0                                                   \\
                0 & 0 & 0                    & 0                    & 0                     & 1                         & 0                                                   \\
                0 & 0 & 0                    & 0                    & 0                     & 0                         & 1
            \end{bmatrix}
            \tag{\ref*{B:eq:F_jacobian_minus_full}}
        \end{equation*}
        \caption{Jacobians of the state transition function for the positive ($\mathbf{F}_k^{+}$) and negative ($\mathbf{F}_k^{-}$) crosswind leeway components.}
        \label{fig:jacobians}
    \end{figure*}

    The state vector of the position of a PIW is then defined as: 

    \begin{equation}
        \mathbf{x}_{k} = \begin{bmatrix}
        \mu_{x}        \\
        \mu_{y}        \\
        \mu_{V_c}      \\
        \mu_{L_d}      \\
        \mu_{L_c}      \\
        \mu_{\theta_c} \\
        \mu_{\theta_w}
        \end{bmatrix},
    \end{equation}
    where $\mu_{x}, \mu_{y}$ are coordinates of the mean position of the PIW. The covariance matrix $\mathbf{P}_k$ is initialized from the incident information as: 

    \begin{equation}
        \mathbf{P}_k = \operatorname{diag}\left(\ \sigma_{x}^2,\ \sigma_{y}^2,\ \sigma_{V_c}^2,\ \sigma_{L_d}^2,\ \sigma_{L_c}^2,\ \sigma_{\theta_c}^2,\ \sigma_{\theta_w}^2\right), 
    \end{equation}
    where $\sigma_{x}, \sigma_{y}$ are the standard deviations of the position of the PIW at the moment of incident. 

    \begin{algorithm}[t]
    \caption{Extended Kalman Filter (EKF)}
    \begin{algorithmic}[1]
        \STATE Initialize the state estimate $\hat{\mathbf{x}}_0$ and covariance matrix $\mathbf{P}_0$.
        \FOR{$k = 1, 2, \dots$}
        \STATE \textbf{Predict Step:}

        \STATE $\check{\mathbf{x}}_k = f(\hat{\mathbf{x}}_{k-1})$ \quad \text{(Nonlinear state transition)} \\
        \IF{$k\% 2 == 0$}
        \STATE $\mathbf{F}_{k-1} = \mathbf{F}_{k-1}^{+}$ \quad \text{(Jacobian for positive crosswind)}
        \ELSE
        \STATE $\mathbf{F}_{k-1} = \mathbf{F}_{k-1}^{-}$ \quad \text{(Jacobian for negative crosswind)}
        \ENDIF
        \STATE $\check{\mathbf{P}}_k = \mathbf{F}_{k-1} \hat{\mathbf{P}}_{k-1} \mathbf{F}_{k-1}^\top + \mathbf{Q}$ \quad \text{(Predicted covariance)} \\

        \STATE \textbf{Update Step:}
        \STATE $\mathbf{y}_k = \mathbf{z}_k - h(\check{\mathbf{x}}_k)$ \quad \text{(Innovation)} \\
        \STATE $\mathbf{S}_k = \mathbf{H}_k \check{\mathbf{P}}_k \mathbf{H}_k^\top + \mathbf{R}$ \quad \text{(Innovation covariance)} \\
        \STATE $\mathbf{K}_k = \check{\mathbf{P}}_k \mathbf{H}_k^\top \mathbf{S}_k^{-1}$ \quad \text{(Kalman gain)} \\
        \STATE $\hat{\mathbf{x}}_k = \check{\mathbf{x}}_k + \mathbf{K}_k \mathbf{y}_k$ \quad \text{(Updated state estimate)} \\
        \STATE $\hat{\mathbf{P}}_k = (\mathbf{I} - \mathbf{K}_k \mathbf{H}_k) \check{\mathbf{P}}_k$ \quad \text{(Updated covariance)}
        \ENDFOR
    \end{algorithmic}
    \label{alg:ekf}
    \end{algorithm}

    The nonlinear state transition function is calculated separately for the positive and negative crosswind leeway components. The mean velocities of a PIW for the positive and negative crosswind components are calculated as: 

    \begin{align}
        \mu_{V_x^{+}} & = e_c \mu_{V_c} \sin\mu_{\theta_c} \nonumber \\
                      & \quad + e_w \left(
        \mu_{V_{ld}} \sin\mu_{\theta_w}
        - \mu_{V_{lc}} \cos\mu_{\theta_w}
        \right),  \label{eq:vel_x_pos}                                \\
        \mu_{V_y^{+}} & = e_c \mu_{V_c} \cos\mu_{\theta_c} \nonumber \\
                      & \quad + e_w \left(
        \mu_{V_{ld}} \cos\mu_{\theta_w}
        + \mu_{V_{lc}} \sin\mu_{\theta_w}
        \right), \label{eq:vel_y_pos}                                 \\
        \mu_{V_x^{-}} & = e_c \mu_{V_c} \sin\mu_{\theta_c} \nonumber \\
                      & \quad + e_w \left(
        \mu_{V_{ld}} \sin\mu_{\theta_w}
        + \mu_{V_{lc}} \cos\mu_{\theta_w}
        \right), \label{eq:vel_x_neg}                                 \\
        \mu_{V_y^{-}} & = e_c \mu_{V_c} \cos\mu_{\theta_c} \nonumber \\
                      & \quad + e_w \left(
        \mu_{V_{ld}} \cos\mu_{\theta_w}
        - \mu_{V_{lc}} \sin\mu_{\theta_w}
        \right), \label{eq:vel_y_neg}
    \end{align}
    with
    \begin{equation}
        e_c = \exp\!\left(-\frac{\sigma_{\theta_c}^2}{2}\right), \qquad
        e_w = \exp\!\left(-\frac{\sigma_{\theta_w}^2}{2}\right).
        \label{eq:exp_factors}
    \end{equation}

    The nonlinear state transition function is calculated at each time step as: 

    \begin{equation}
        f(\hat{\mathbf{x}}_{k-1}) = \begin{bmatrix}
        \hat{x}_{k-1}+\mu_{V_x} dt \\
        \hat{y}_{k-1}+\mu_{V_y} dt \\
        \mu_{V_c}                  \\
        \mu_{L_d}                  \\
        \mu_{L_c}                  \\
        \mu_{\theta_c}             \\
        \mu_{\theta_w}
        \end{bmatrix}.
    \end{equation}
    \refstepcounter{equation}\label{B:eq:F_jacobian_plus_full}%
    \refstepcounter{equation}\label{B:eq:F_jacobian_minus_full}%
    The Jacobians of the state transition function, for the positive and negative crosswind components, are calculated by differentiating Equations~\eqref{eq:vel_x_pos}--\eqref{eq:vel_y_neg} with respect to the state $x_{k}$. The Jacobians are given in Equations~\eqref{B:eq:F_jacobian_plus_full} and~\eqref{B:eq:F_jacobian_minus_full}, shown in Figure~\ref{fig:jacobians}.

    The process noise for the propagation of the covariance is defined as:

    \begin{equation}
        \mathbf{Q} = q \cdot \mathbf{I}_{7x7},
    \end{equation}
    where $q$ is a tunable parameter that scales the process noise of the filter. 

    The incident report contains information regarding the initial position of the incident and the weather conditions of the area. The measurement vector is defined as: 
    \begin{equation}
        \mathbf{z}_k =
        \begin{bmatrix}
            \mu_{V_c} & \mu_{L_d} & \mu_{L_c} &
            \mu_{\theta_c} & \mu_{\theta_w}
        \end{bmatrix}^{\top}.
        \label{eq:measurement_vector}
    \end{equation}
    The incident report parameters are treated as constant measurements throughout the search operation. The Jacobian of the measurement function is defined as: 
    \begin{equation}
    \mathbf{H}_k = \begin{bmatrix}
        \mathbf{0}_{5x2} &  & \mathbf{I}_{5x5}
    \end{bmatrix}.
    \label{B:eq:H_Jacobian}
    \end{equation}
    with measurement noise: 
    \begin{equation}
        \mathbf{R} = r \cdot \mathbf{I}_{5x5},
    \label{B:eq:measurement_noise}
    \end{equation}
    where $r$ is a tunable parameter that scales the measurement noise of the filter.

    The EKF alternates between positive and negative crosswind leeway formulations during state prediction and covariance propagation. This alternating approach is an approximation that gives equal weights to both crosswind directions, similar to~\cite{angelis2027dynamic}. For the experimental evaluation, the process and measurement noise scaling parameters are set to $q = 4.0$ and $r = 1.0$, respectively, following the tuning procedure presented in \cite{angelis2027dynamic}. The full EKF algorithm is shown in Algorithm~\ref{alg:ekf}.

    The drift predictor uses the EKF formulation for predicting the search area for the PIW. The module is initialized from the incident report, and the filter is propagated forward from the time of the incident report to the present. Then it outputs at 1~Hz the mean $X_k$ and covariance $P_k$ of the predicted PIW position to the belief module. The mean and covariance are used to define an ellipse that is used as the probable search area.

\section{ONLINE BELIEF PROPAGATION}
\label{sec:belief}

    \begin{figure}[t]
        \centering
        \includegraphics[width=\columnwidth]{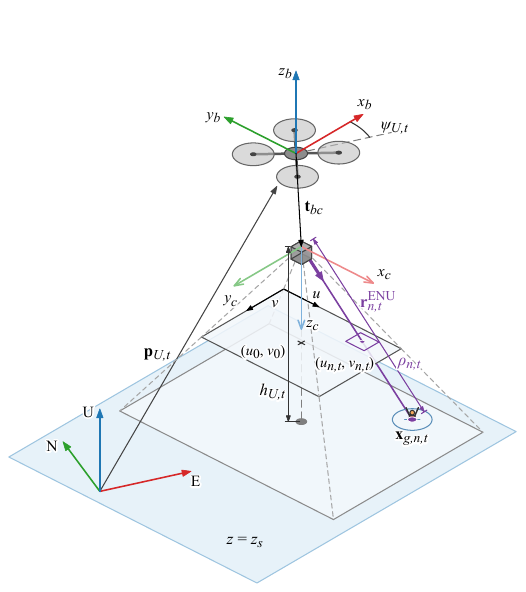}
        \caption{Geometric representation of the camera-based georeferencing model. The UAV body and camera reference frames are shown relative to the East-North-Up (ENU) world frame. A detection at image coordinates (u$_{n,t}$,v$_{n,t}$) is back-projected along the viewing ray $\mathbf{r}^{\mathrm{ENU}}_{n,t}$, which intersects the assumed planar sea surface at the estimated target position $\mathbf{x}_{g,n,t}$.}
    \label{fig:reference-frames}
    \end{figure}

    \subsection{Detector}
    \label{sec:detector_node}
    
    The detector module is responsible for processing the acquired images from the onboard cameras, to identify and localize objects on the sea surface. For each image acquired at time $t$, the onboard detector produces a set of detections $\mathcal D_t=\{d_{n,t}\}_{n=1}^{N_t}$, where $N_t$ is the number of detections. Each detection is represented as:
    \begin{equation}
        d_{n,t} = (\mathbf B_{n,t},\chi_{n,t},c_{n,t}),
    \end{equation}
    where $\mathbf B_{n,t}$ is the bounding box in image coordinates, $\chi_{n,t}$ is the predicted object class, and $c_{n,t}$ is the corresponding confidence score, so that:
    \begin{equation}
        \mathbf B_{n,t} =
        \bigl[u_{n,t}^{\min},u_{n,t}^{\max},
            v_{n,t}^{\min},v_{n,t}^{\max}\bigr],
    \end{equation}
    \begin{equation}
        \chi_{n,t}=\underset{m\in\mathcal C}{\arg\max}\,c_{n,t}^{(m)},
    \end{equation}
    \begin{equation}
        c_{n,t}=\max_{m\in\mathcal C}c_{n,t}^{(m)}.
    \end{equation}
    Here, $c_{n,t}^{(m)}$ is the confidence score assigned to class $m$, and $\mathcal C$ is the set of detectable object classes:
    \begin{equation}
        \begin{aligned}
        \mathcal C=\{&\text{swimmer},\text{boat},\text{jetski},\\
        &\text{life-saving appliance},\text{buoy}\}.
        \end{aligned}
    \end{equation}

    Since the search focuses on PIWs, only detections classified as ``swimmer'' with confidence scores exceeding the filtering threshold $c_{\mathrm{ft}}$ are retained:
    \begin{equation}
        \mathcal D_t^\star=\left\{
        d_{n,t}\in\mathcal D_t:
        \chi_{n,t}=\text{swimmer},\;
        c_{n,t}>c_{\mathrm{ft}}
        \right\}.
    \end{equation}

    \subsection{Observation model}
    \label{sec:observation_model_node}

    The observation model georeferences the retained detections and associates them into tracks for updating the spatial belief. For each detection, the bounding-box centroid is calculated as:
    \begin{equation}
        u_{n,t} =\tfrac12\bigl(u_{n,t}^{\min}+u_{n,t}^{\max}\bigr),
    \end{equation}
    \begin{equation}
        v_{n,t} =\tfrac12\bigl(v_{n,t}^{\min}+v_{n,t}^{\max}\bigr).
    \end{equation}

    We use the pinhole camera model to relate image coordinates to the camera reference frame~\cite{Hartley2004MultipleViewGeometry}. The geometric configuration of the UAV, camera, and world reference frames is shown in Figure~\ref{fig:reference-frames}. The camera intrinsic matrix is defined as:
    \begin{equation}
        \mathbf K_{\mathrm{cam}}=
        \begin{bmatrix}
        f_u&0&u_0\\
        0&f_v&v_0\\
        0&0&1
        \end{bmatrix}.
    \end{equation}
    where $f_u$ and $f_v$ are the focal lengths in pixels along the horizontal and vertical image axes, respectively, and $(u_0,v_0)$ is the principal point. These parameters are calculated from the image dimensions and the camera field of view:
    \begin{equation}
        f_u=\frac{W_{\mathrm{img}}}{2\tan(\Phi_x/2)}.
    \end{equation}
    \begin{equation}
        f_v=\frac{H_{\mathrm{img}}}{2\tan(\Phi_y/2)}.
    \end{equation}
    \begin{equation}
        (u_0,v_0)=\left(\frac{W_{\mathrm{img}}}{2},
                          \frac{H_{\mathrm{img}}}{2}\right).
    \end{equation}
    where $W_{\mathrm{img}}$ and $H_{\mathrm{img}}$ are the image width and height in pixels, and $\Phi_x$ and $\Phi_y$ are the horizontal and vertical field of view of the camera, respectively.

    The viewing direction of each detection is obtained by back-projecting its bounding-box centroid through the camera intrinsic matrix. The resulting unit ray in the camera reference frame is:

    \begin{equation}
        \mathbf r_{n,t}^{c}=
        \frac{\mathbf K_{\mathrm{cam}}^{-1}
        [u_{n,t},v_{n,t},1]^\top}
        {\left\|\mathbf K_{\mathrm{cam}}^{-1}
        [u_{n,t},v_{n,t},1]^\top\right\|_2}.
    \end{equation}

    The viewing ray is transformed into the East-North-Up (ENU) reference frame using the UAV attitude and camera-to-body rotation:
    \begin{equation}
        \mathbf r_{n,t}^{\mathrm{ENU}}=
        \mathbf R_{nb}(\boldsymbol\Theta_{U,t})
        \mathbf R_{bc}\mathbf r_{n,t}^{c}.
    \end{equation}
    where:
    \begin{equation}
        \mathbf R_{nb}(\boldsymbol\Theta_{U,t})=
        \mathbf R_z(\psi_{U,t})
        \mathbf R_y(\vartheta_{U,t})
        \mathbf R_x(\phi_{U,t}).
    \end{equation}
    Here, $\boldsymbol\Theta_{U,t}=(\phi_{U,t},\vartheta_{U,t},\psi_{U,t})$ denotes the UAV roll, pitch, and yaw angles. The UAV body frame follows the Forward-Left-Up (FLU) convention. For the fixed downward-facing camera mounting, the camera-to-body rotation is:

    \begin{equation}
        \mathbf R_{bc}=
        \begin{bmatrix}
        0&-1&0\\
        -1&0&0\\
        0&0&-1
        \end{bmatrix}.
    \end{equation}
    This transformation aligns the image upward direction with the UAV forward axis, the image right direction with the body right axis, and the optical axis with the body downward direction.

    The camera position in the ENU frame is calculated from the UAV position $\mathbf p_{U,t}$ and the fixed body-frame displacement $\mathbf t_{bc}$ from the UAV reference point to the camera center:

    \begin{equation}
        \mathbf o_{c,t}=
        \mathbf p_{U,t}+
        \mathbf R_{nb}(\boldsymbol\Theta_{U,t})\mathbf t_{bc}.
    \end{equation}

    The sea surface is approximated as a horizontal plane at elevation $z=z_s$, with the camera height above the surface given by $h_{U,t}=o_{c,z,t}-z_s$. The georeferenced detection position $\mathbf x_{g,n,t}$ is obtained by intersecting the viewing ray with this plane:

    \begin{equation}
        \mathbf x_{g,n,t}=\mathbf o_{c,t}+
        \rho_{n,t}\mathbf r_{n,t}^{\mathrm{ENU}}.
    \end{equation}
    \begin{equation}
        \rho_{n,t}=
        \frac{z_s-o_{c,z,t}}{r_{n,t,z}^{\mathrm{ENU}}}
        =\frac{h_{U,t}}{-r_{n,t,z}^{\mathrm{ENU}}}.
        \label{eq:georef}
    \end{equation}
    where $\rho_{n,t}$ is the distance along the unit viewing ray from the camera center to the estimated detection position.

    For the special case of a downward-facing camera with $\phi_{U,t}=\vartheta_{U,t}=0$, the optical axis is aligned with the downward vertical direction. The horizontal components of the ray intersection can then be written as:  

    \begin{equation}
        \begin{bmatrix}x_{g,n,t,E}\\x_{g,n,t,N}\end{bmatrix}
        =\begin{bmatrix}o_{c,t,E}\\o_{c,t,N}\end{bmatrix}
        +h_{U,t}\mathbf R_2(\psi_{U,t})
        \begin{bmatrix}
        -(v_{n,t}-v_0)/f_v\\
        -(u_{n,t}-u_0)/f_u
        \end{bmatrix}.
    \end{equation}
    where $\mathbf R_2(\psi_{U,t})$ is the planar rotation matrix corresponding to the UAV yaw angle.

    In either case, the resulting horizontal coordinates $(x_{g,n,t,E},x_{g,n,t,N})$ represent the estimated detection positions in the ENU frame. These detections are temporally associated into tracks within each observation model update interval. Tracks containing at least one associated detection are retained across consecutive update intervals, while tracks receiving no new detections are discarded. To ensure that belief updates are driven by consistent observations, only tracks with more than three detections within an update interval are considered. The corresponding belief update accounts for the confidence scores of the associated detections, allowing stronger evidence to produce a greater increase in the estimated probability of target presence. This approach reduces the influence of isolated false positives while reinforcing regions where repeated, consistent detections provide stronger evidence of a PIW.

    \begin{figure}[t]
        \centering
        \includegraphics[width=\columnwidth]{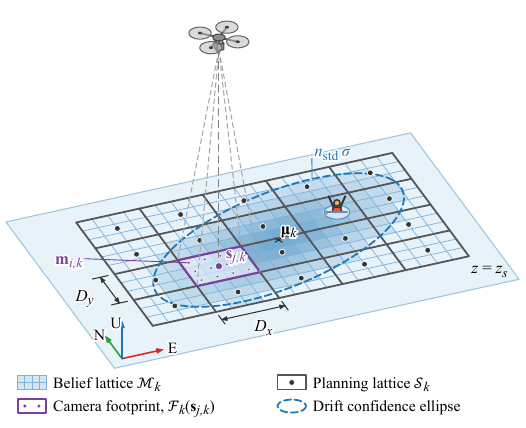}
        \caption{Relationship between the belief and path-planning lattices. The planning lattice $\mathcal S_k$ is discretized according to the camera footprint dimensions $D_x$ and $D_y$. Each planning node $\mathbf s_{j,k}$ aggregates the posterior probabilities of belief cells centered at $\mathbf m_{i,k}$ within its footprint $\mathcal F_k(\mathbf s_{j,k})$. The dashed ellipse represents the predicted PIW position uncertainty, centered at the drift mean $\boldsymbol\mu_k$.}
        \label{fig:lattices}
    \end{figure}

    \subsection{Belief node}
    \label{sec:belief_node}

    The belief node maintains a discrete probability distribution that represents the estimated location of a PIW. The search region is defined by the predicted PIW position and its associated uncertainty, estimated by the drift EKF. This region is discretized into a lattice of cells, each assigned a prior probability based on the predicted Gaussian distribution. The prior probability $\pi_{i,k}$ associated with each cell $i$ at time step $k$ is proportional to:

    \begin{equation}
        \pi_{i,k}\propto
        \mathcal N\!\left(
        \mathbf m_{i,k};\boldsymbol\mu_k,\boldsymbol\Sigma_k
        \right).
    \end{equation}
    where $\mathbf m_{i,k}$ is the center of cell $i$, $\boldsymbol\mu_k$ is the predicted PIW position mean, and $\boldsymbol\Sigma_k$ is the corresponding position covariance, both extracted from the drift EKF. The distribution is restricted to an $n_{\mathrm{std}}$ standard deviation confidence ellipse. As the drift prediction evolves, the lattice follows the updated mean, while the prior is recomputed using the latest covariance.

    The belief is updated by accumulating evidence from camera observations over fixed time intervals. For each interval, the observation model estimates the detection probability for every cell within the camera footprint. When multiple observations cover the same cell within an interval, the maximum detection probability is retained to avoid treating consecutive camera frames as independent observations.

    Only confirmed tracks from the observation model are considered in the belief update. The confidence score of each track is obtained from the median of its associated detection scores within the observation interval, and is converted into a likelihood ratio using prior-corrected Platt scaling~\cite{platt1999,Saerens2002PriorCorrection}:

    \begin{equation}
        \operatorname{LR}_{j,k}
        =\exp\!\left(a\,\operatorname{logit}(\bar c_{j,k})+b\right),
    \end{equation}
    where $\bar c_{j,k}$ is the track confidence score of track $j$ in observation interval $k$, and $a$ and $b$ are the calibration parameters. Platt scaling is fitted to individual detections using the validation dataset. Since the fitted posterior probabilities incorporate the class prior of that dataset, the intercept is corrected by subtracting the logarithm of the matched-to-unmatched detection prior odds. This converts the calibrated posterior odds into a likelihood ratio, avoiding counting the class prior in the spatial belief twice.

    Each cell maintains an accumulated evidence factor $E_{i,k}$, initialized to $E_{i,0}=1$ and updated at the end of each observation interval according to:

    \begin{equation}
        E_{i,k+1}=E_{i,k}
        \begin{cases}
        1-p_{\mathrm d,i,k},
        &\text{no track},\\
        1+p_{\mathrm d,i,k}(\mathrm{LR}_{j,k}-1),
        &\text{track},\\
        1,&\text{not observed},
        \end{cases}
    \end{equation}
    where $p_{\mathrm d,i,k}$ is the maximum detection probability of cell $i$ over the observation interval $k$. A cell is observed if it lies within the camera footprint in at least one frame of the interval. The first two cases correspond to observed cells without and with a confirmed track, respectively. This formulation reduces the probability of PIW presence in regions searched without detections and incorporates confidence-weighted evidence in cells associated with confirmed tracks. Unobserved cells retain their accumulated evidence. Finally, the posterior probability of each cell $\beta_{i,k}$ is calculated by combining the drift prior and the accumulated evidence, so that:

    \begin{equation}
        \beta_{i,k}=
        \frac{\pi_{i,k}E_{i,k}}
        {\displaystyle\sum_{h=1}^{M_k}\pi_{h,k}E_{h,k}},
        \label{eq:belief_posterior}
    \end{equation}
    where $M_k$ is the number of lattice cells at observation interval $k$.

    The resulting probability distribution combines the predicted PIW drift with the visual observations and provides the spatial belief used by the search planner.

\section{PATH PLANNING}
\label{sec:path_planning}

The path planner is responsible for producing position setpoints for the flight controller to follow. It utilizes the current belief every time a path is completed to create a new plan towards the highest probability node.

The path planner does not plan directly on the belief lattice. It uses the same search region as the belief module but discretizes it based on the field of view of the cameras, so that each node is spaced one camera footprint apart, as shown in Figure~\ref{fig:lattices}. Let:

\begin{equation}
    \mathcal S_k=\{\mathbf s_{j,k}\}_{j=1}^{N_k}.
\end{equation}

\begin{equation}
    \mathcal M_k=\{\mathbf m_{i,k}\}_{i=1}^{M_k}.
\end{equation}
where $\mathcal S_k$ and $\mathcal M_k$ are the planning and belief lattices at time step $k$, respectively. The vectors $\mathbf s_{j,k}$ and $\mathbf m_{i,k}$ represent the positions of planning node $j$ and belief cell $i$, while $N_k$ and $M_k$ denote their respective numbers. The planning node probability is then calculated from the aggregated belief cell probabilities as:

\begin{equation}
    \gamma_{j,k} =
    \frac{
    \displaystyle\sum_{\mathbf m_{i,k}\in\mathcal F_k(\mathbf s_{j,k})}
    \beta_{i,k}
    }{
    \displaystyle\sum_{\ell=1}^{N_k}
    \sum_{\mathbf m_{i,k}\in\mathcal F_k(\mathbf s_{\ell,k})}
    \beta_{i,k}
    },
    \label{eq:node_probability}
\end{equation}
where $\beta_{i,k}$ is the posterior probability of belief cell $i$ from~\eqref{eq:belief_posterior}, and $\mathcal F_k(\mathbf s_{j,k})$ is the set of belief cells within the footprint of planning node $\mathbf s_{j,k}$, defined as:

\begin{equation}
    \begin{aligned}
    \mathcal F_k(\mathbf s_{j,k})=
    \bigl\{\mathbf m_{i,k}\in\mathcal M_k:\;&
    |m_{i,k,x}-s_{j,k,x}|\le D_x/2,\\
    &|m_{i,k,y}-s_{j,k,y}|\le D_y/2\bigr\},
    \end{aligned}
\end{equation}
where $D_x$ and $D_y$ are the footprint dimensions. The normalization is performed only over the region covered by the planning node footprints, rather than the entire belief lattice. Therefore, $\gamma_{j,k}$ represents the conditional probability of the PIW being located within the footprint of node $j$.

At each planning step, the planner receives the updated probabilities for the planning nodes, which are calculated by Equation~\eqref{eq:node_probability}. Neighboring nodes are connected and the traversal cost between them is calculated as:

\begin{equation}
    \begin{aligned}
    w_{j\ell,k}={}&
    \left\|\mathbf s_{\ell,k}-\mathbf s_{j,k}\right\|_2\\
    &\times\left(1-
    \frac{\gamma_{\ell,k}}
    {\displaystyle\max_{h\in\{1,\ldots,N_k\}}\gamma_{h,k}}
    \right).
    \end{aligned}
    \label{eq:edge_cost}
\end{equation}
where $w_{j\ell,k}$ is the traversal cost from planning node $j$ to neighboring node $\ell$, and $\|\mathbf s_{\ell,k}-\mathbf s_{j,k}\|_2$ is the Euclidean distance between them. Probable and unexplored nodes are cheap to traverse to, whereas searched nodes without detections become expensive. The current node is used as the path start node and the highest probability node is chosen as the target path node. Then, Dijkstra's algorithm is used to calculate the path towards the target node~\cite{Dijkstra1959ShortestPath}. The nodes of the plan are continuously translated with the drift mean $\boldsymbol\mu_k$, so that the path stays fixed relative to the drifting area.

The UAV follows the waypoints in order. A waypoint is considered reached when the UAV is within its capture radius. The belief node updates continuously the probabilities of the belief cells while the UAV follows the plan. When the plan target node is reached, the planner calculates the updated probabilities for the planning nodes and then replans towards the new highest probability node. Committing to a path and replanning only when it is completed prevents the UAV from oscillating between intermediate nodes. If no detections occur, the accumulated evidence in the path footprint is reduced, and the planner avoids revisiting this area. This pattern is disturbed only when the posterior probability of a belief cell exceeds the detection threshold, initiating the validation process, where the UAV follows the drifting cell that contains the detected object track until the belief either concentrates sufficiently or decays. In the first case, the track is confirmed (positive validation) and RTL is initiated, and in the latter case (negative validation), the belief for the specific cell is reduced, and the UAV resumes the plan.

\section{EXPEDITION 1: DATA COLLECTION (AUGUST 2025)}
\label{sec:expedition1}
\begin{figure}[t]
    \centering
    \includegraphics[angle=90,width=\columnwidth]{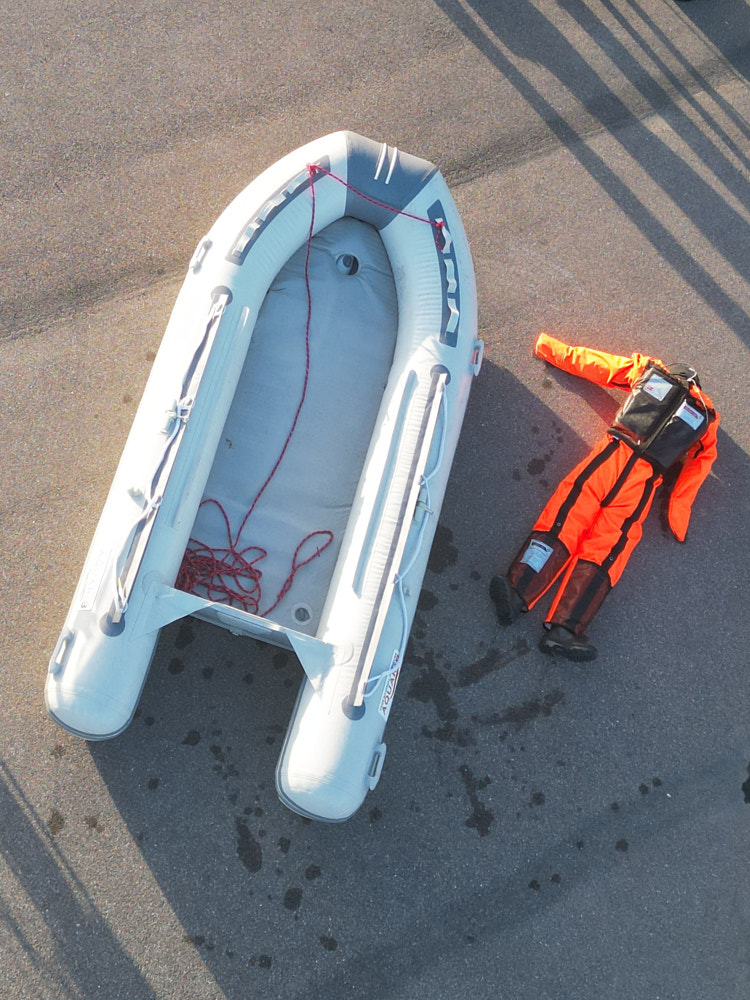}
    \caption{Experimental setup for Expedition 1. The SAR mannequin equipped with a thermal head that is used for the data collection is shown next to the boat that is used to transport it.}
    \label{fig:exp1-setup}
\end{figure}

The first expedition was conducted from 19 to 25 of August 2025 at Sj{\ae}llands Odde. The main purpose of this expedition was to collect data from the real world using the UAV platform from Section~\ref{sec:system_overview}-\ref{sec:hardware-platform}. The setup for these experiments is shown in Figure~\ref{fig:exp1-setup}. 

\begin{figure*}[tp]
        \centering
        \setlength{\tabcolsep}{1pt}
        \renewcommand{\arraystretch}{0.4}
        \newcommand{\dslab}[1]{\rotatebox{90}{\makebox[0.1125\textwidth]{\footnotesize #1}}}
        \begin{tabular}{@{}ccccc@{}}
            \multicolumn{5}{@{}l}{\footnotesize (a) Sea only} \\
            \dslab{RGB} & \includegraphics[width=0.15\textwidth]{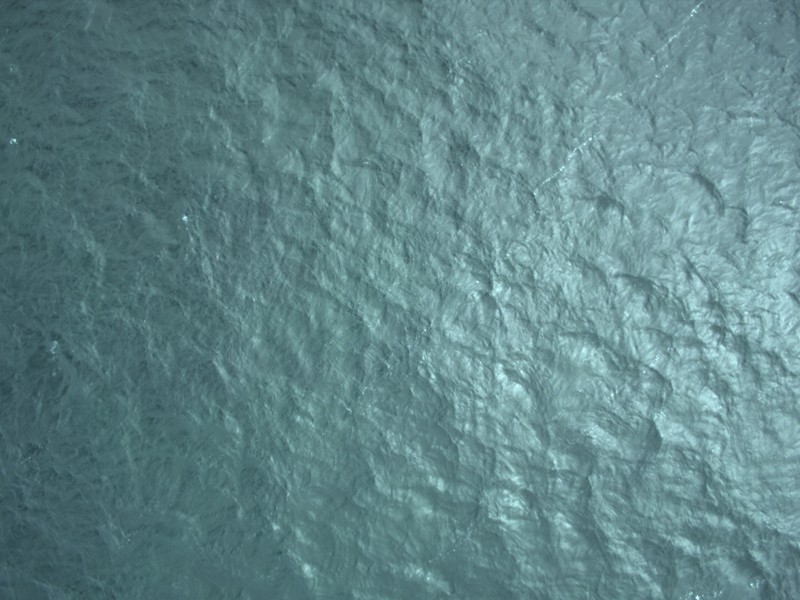} & \includegraphics[width=0.15\textwidth]{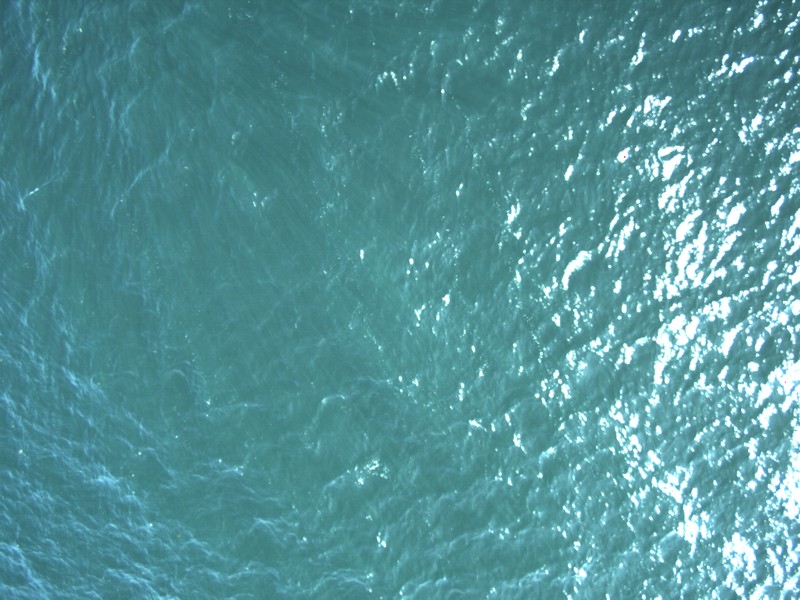} & \includegraphics[width=0.15\textwidth]{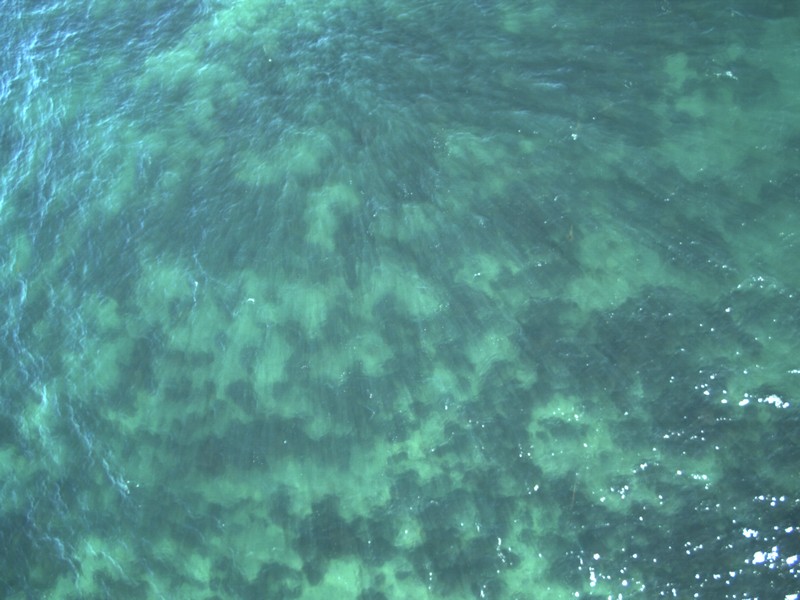} & \includegraphics[width=0.15\textwidth]{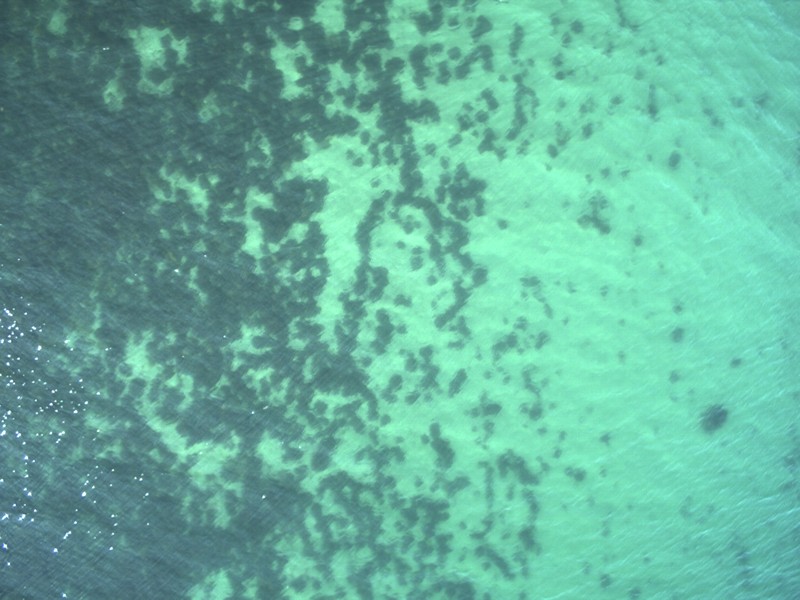} \\
            \dslab{NIR} & \includegraphics[width=0.15\textwidth]{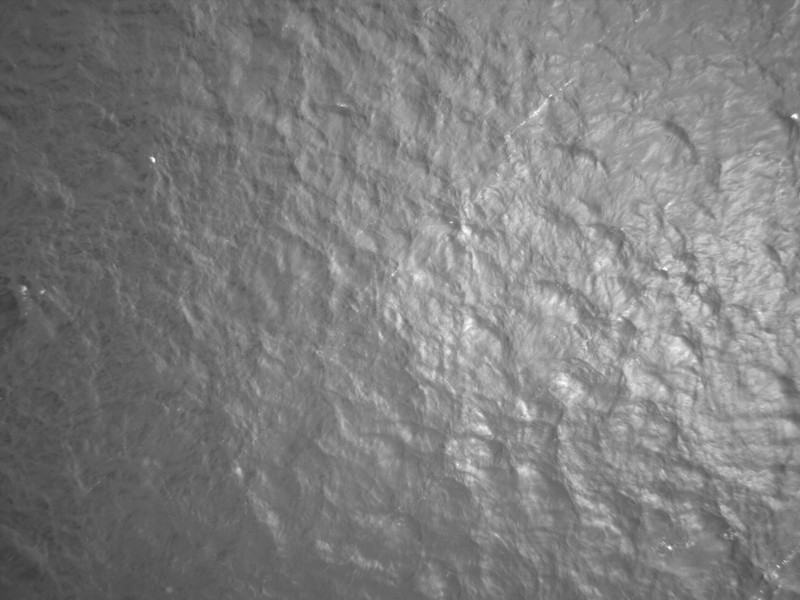} & \includegraphics[width=0.15\textwidth]{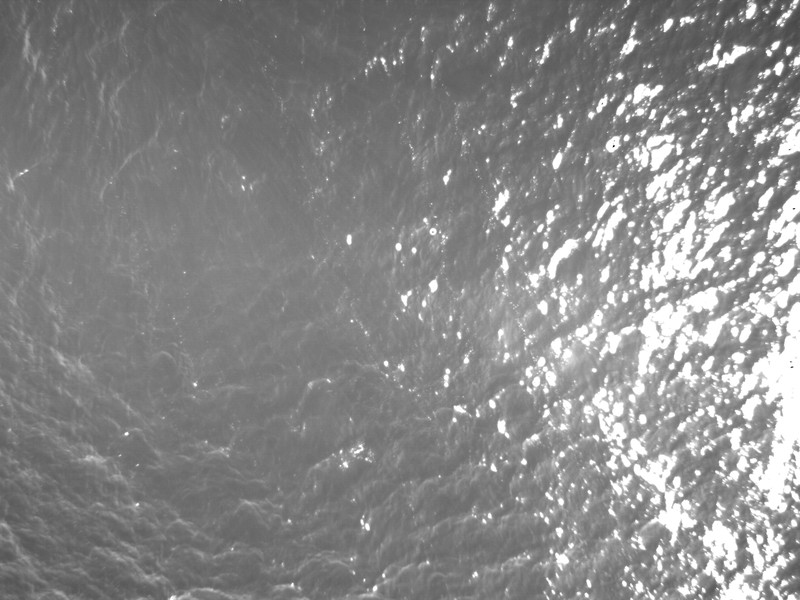} & \includegraphics[width=0.15\textwidth]{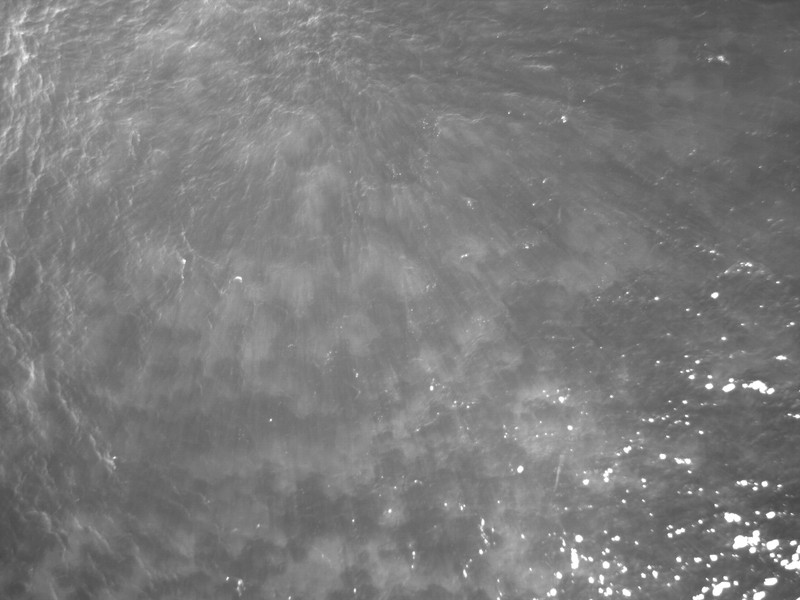} & \includegraphics[width=0.15\textwidth]{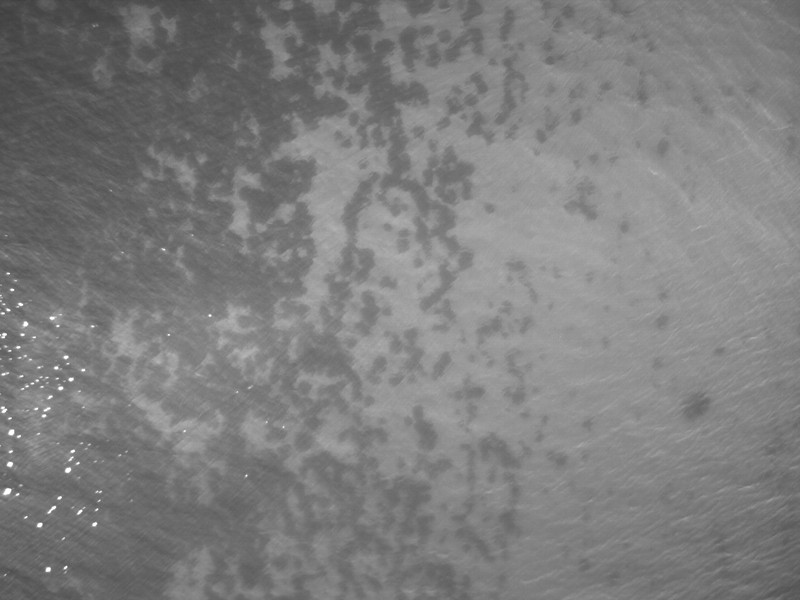} \\
            \dslab{TIR} & \includegraphics[width=0.15\textwidth]{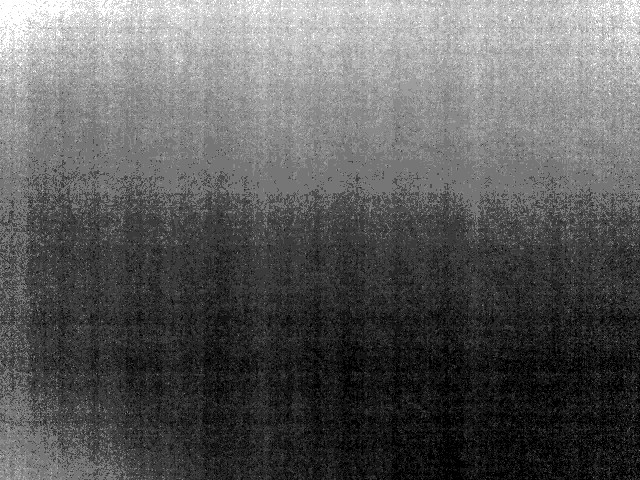} & \includegraphics[width=0.15\textwidth]{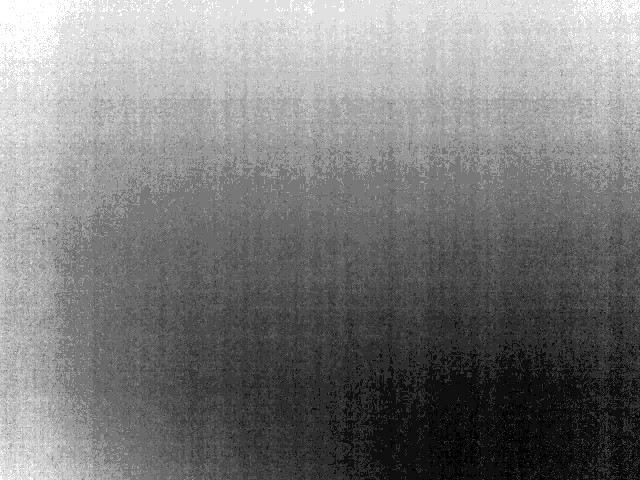} & \includegraphics[width=0.15\textwidth]{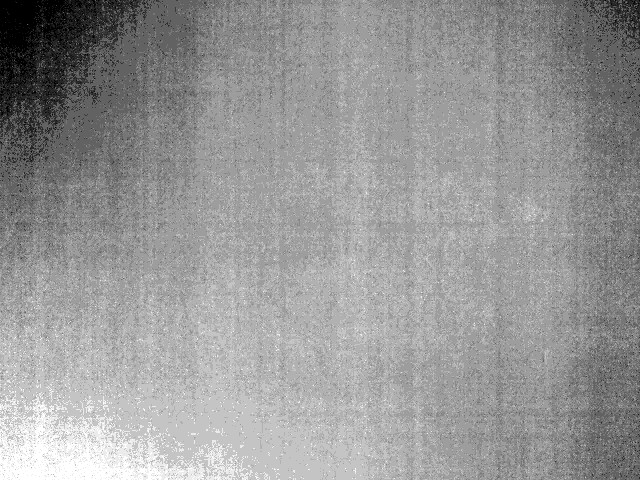} & \includegraphics[width=0.15\textwidth]{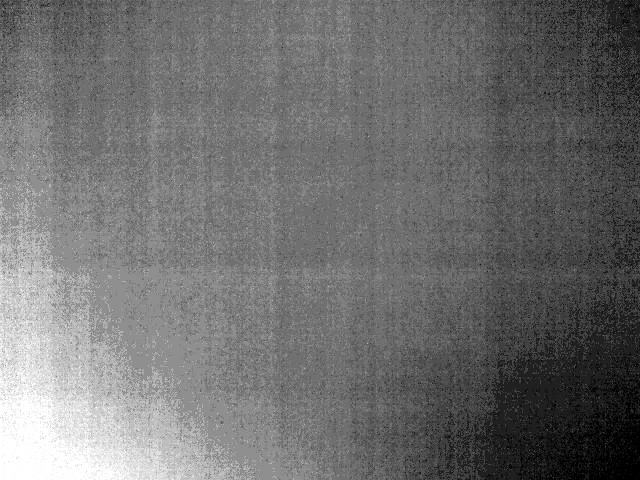} \\[2pt]
            \multicolumn{5}{@{}l}{\footnotesize (b) Good illumination: mannequin hot in TIR (left) and cold in TIR (right)} \\
            \dslab{RGB} & \includegraphics[width=0.15\textwidth]{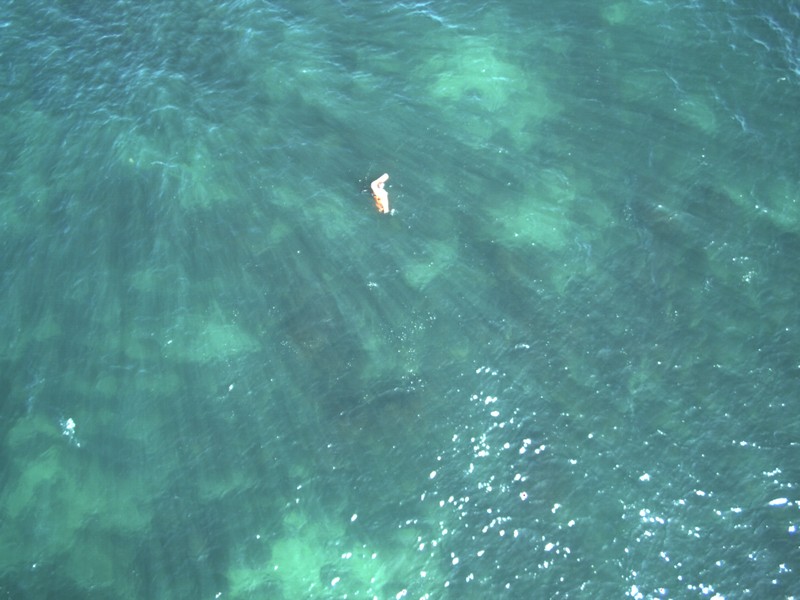} & \includegraphics[width=0.15\textwidth]{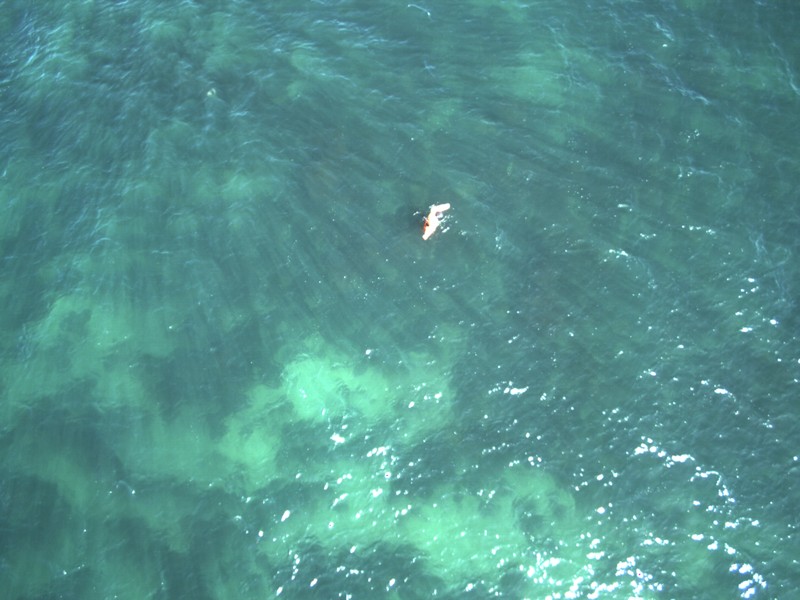} & \includegraphics[width=0.15\textwidth]{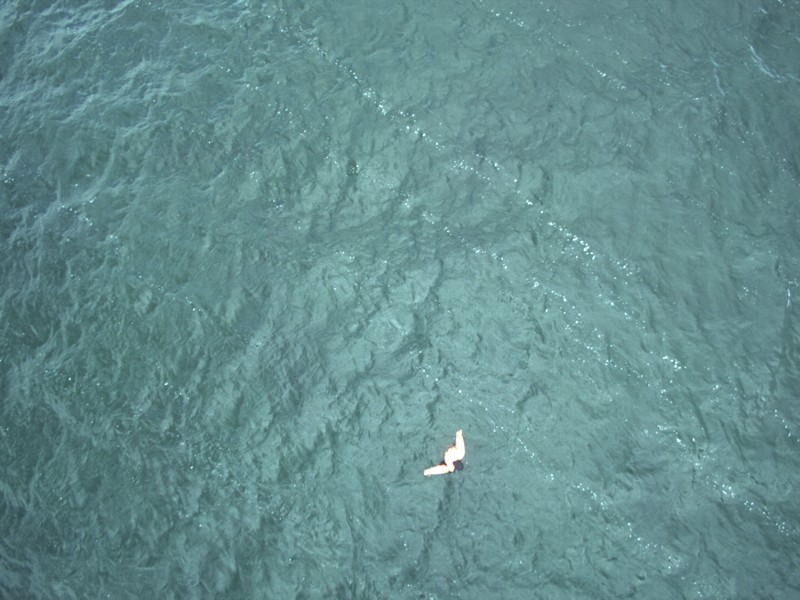} & \includegraphics[width=0.15\textwidth]{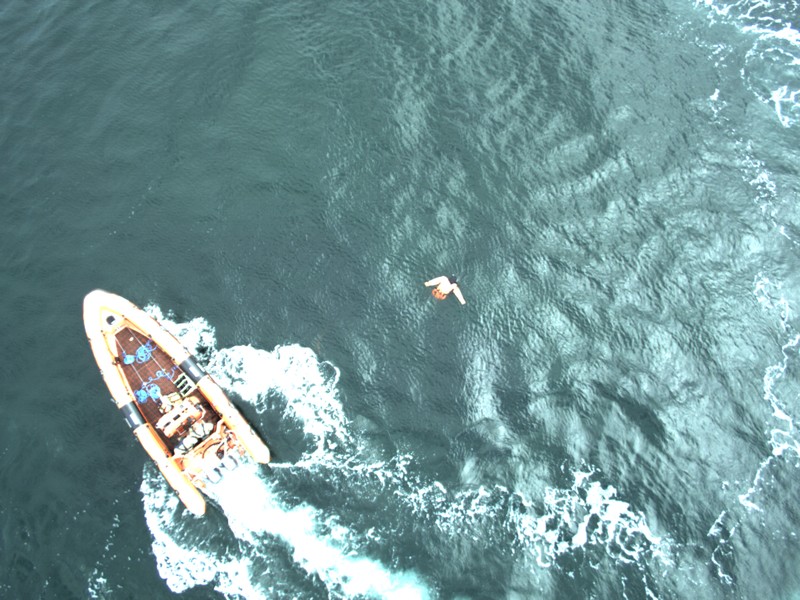} \\
            \dslab{NIR} & \includegraphics[width=0.15\textwidth]{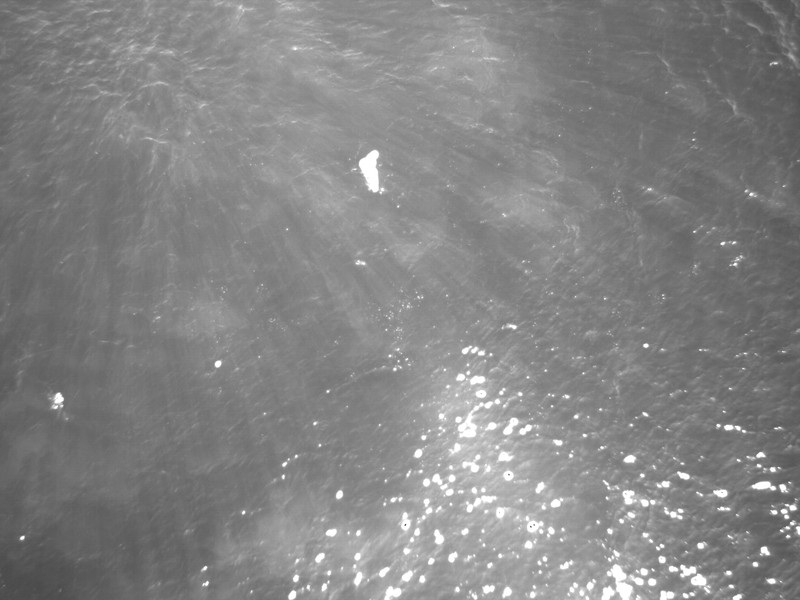} & \includegraphics[width=0.15\textwidth]{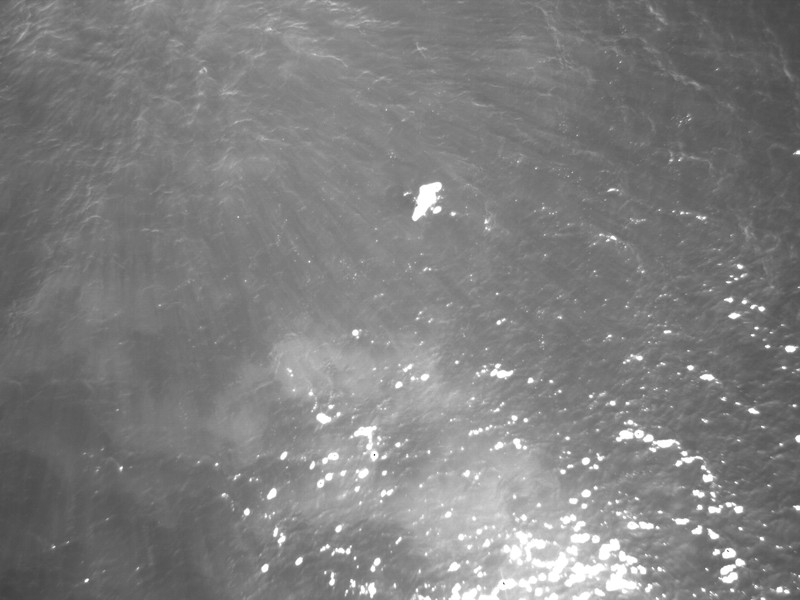} & \includegraphics[width=0.15\textwidth]{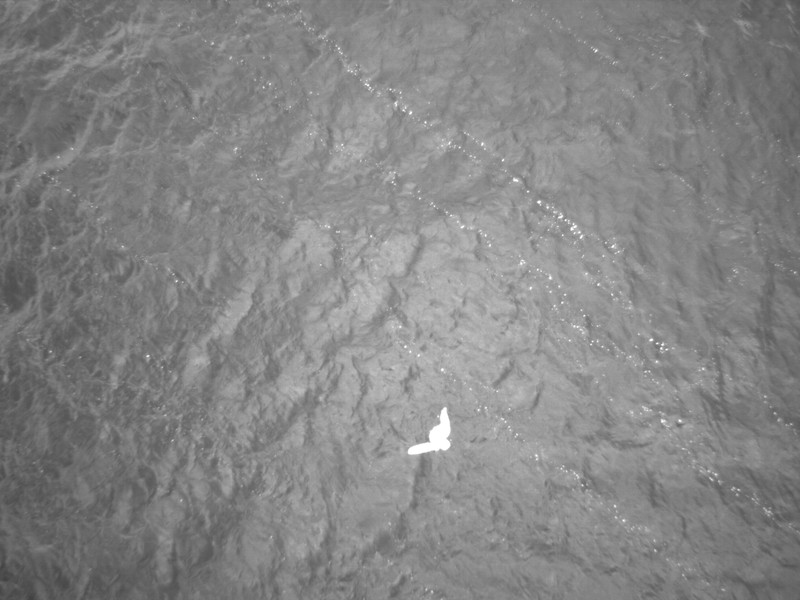} & \includegraphics[width=0.15\textwidth]{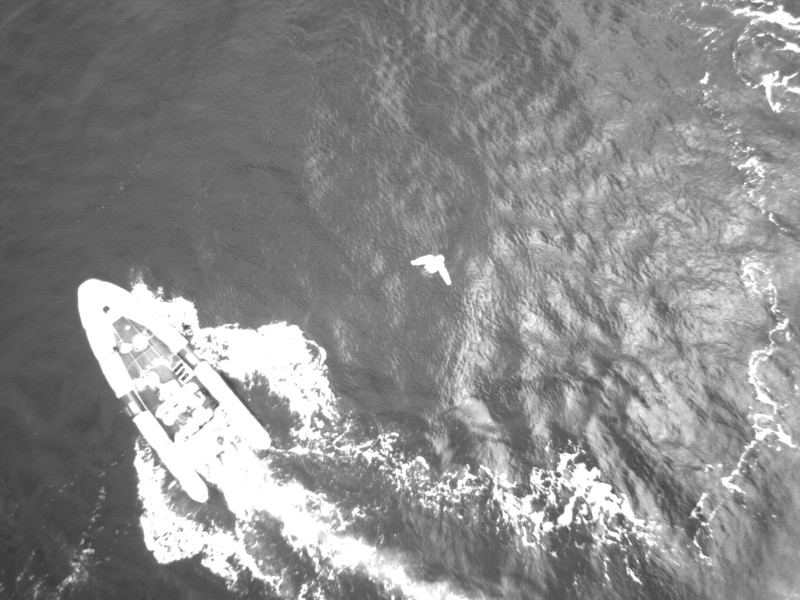} \\
            \dslab{TIR} & \includegraphics[width=0.15\textwidth]{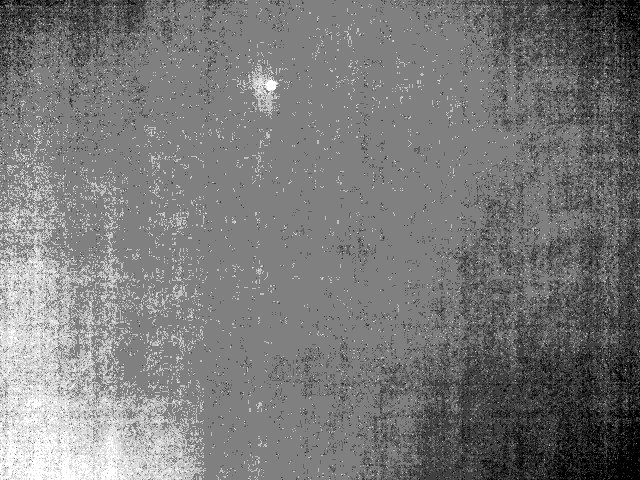} & \includegraphics[width=0.15\textwidth]{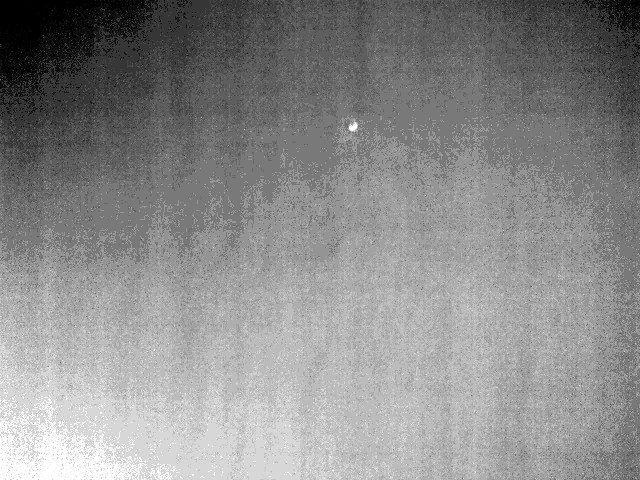} & \includegraphics[width=0.15\textwidth]{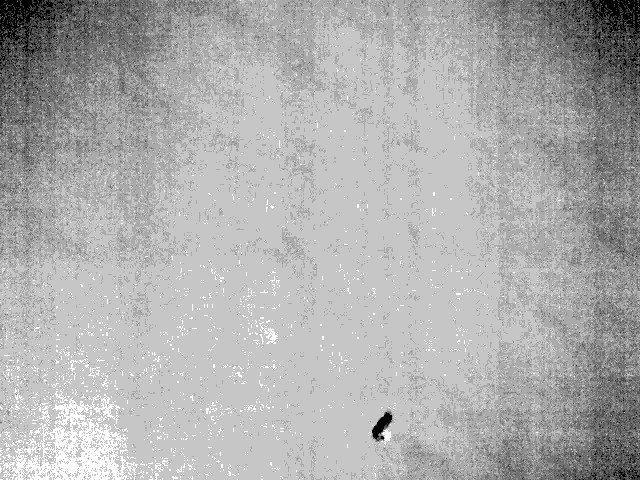} & \includegraphics[width=0.15\textwidth]{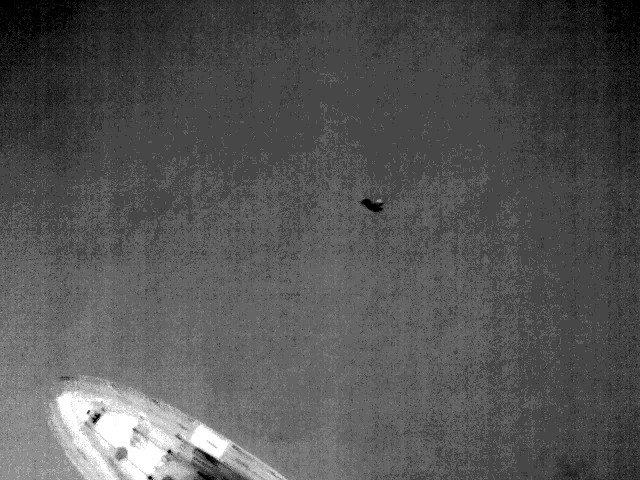} \\[2pt]
            \multicolumn{5}{@{}l}{\footnotesize (c) Bad illumination (sun glint): mannequin hot in TIR (left) and cold in TIR (right)} \\
            \dslab{RGB} & \includegraphics[width=0.15\textwidth]{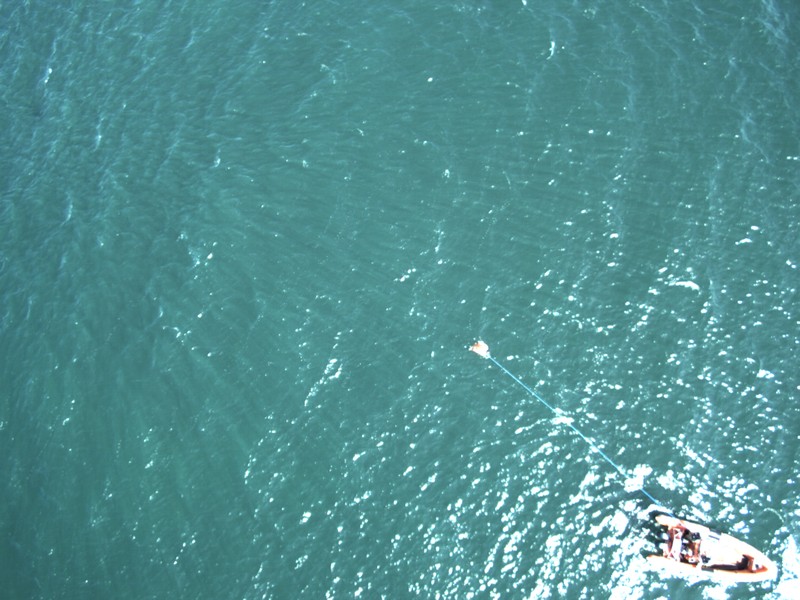} & \includegraphics[width=0.15\textwidth]{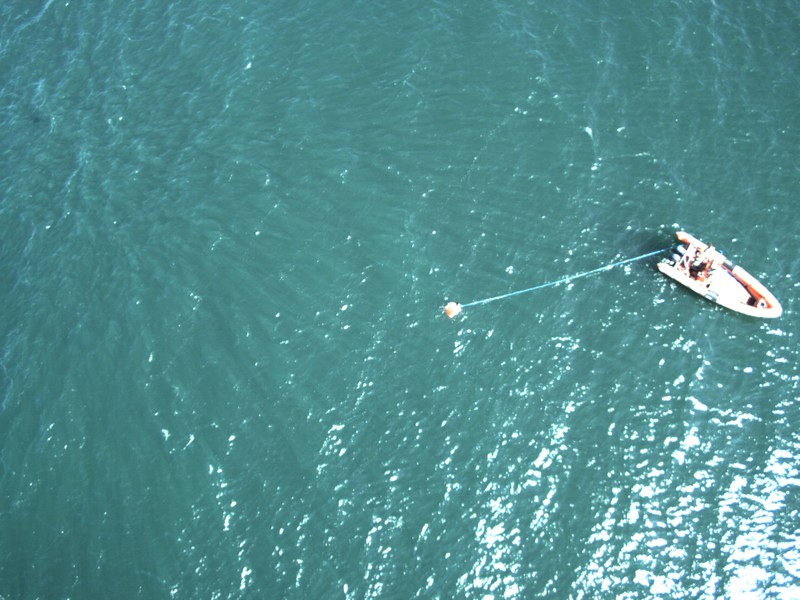} & \includegraphics[width=0.15\textwidth]{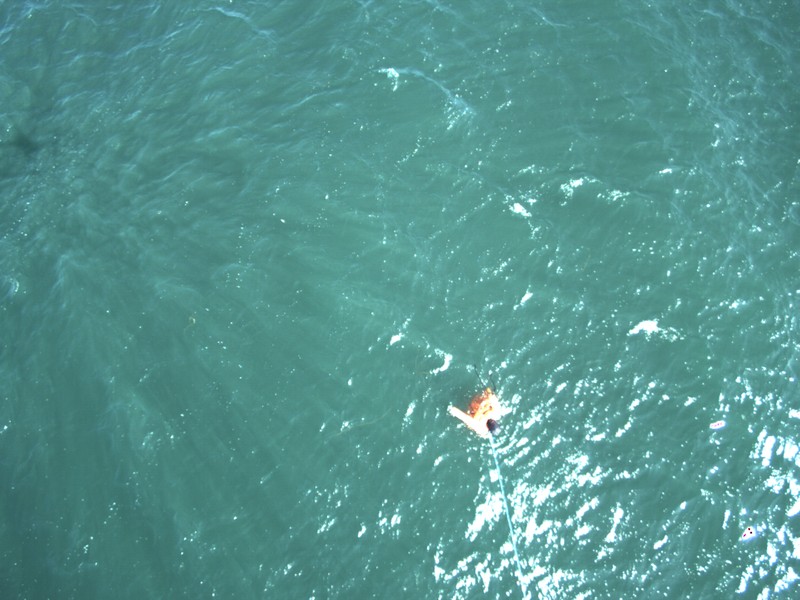} & \includegraphics[width=0.15\textwidth]{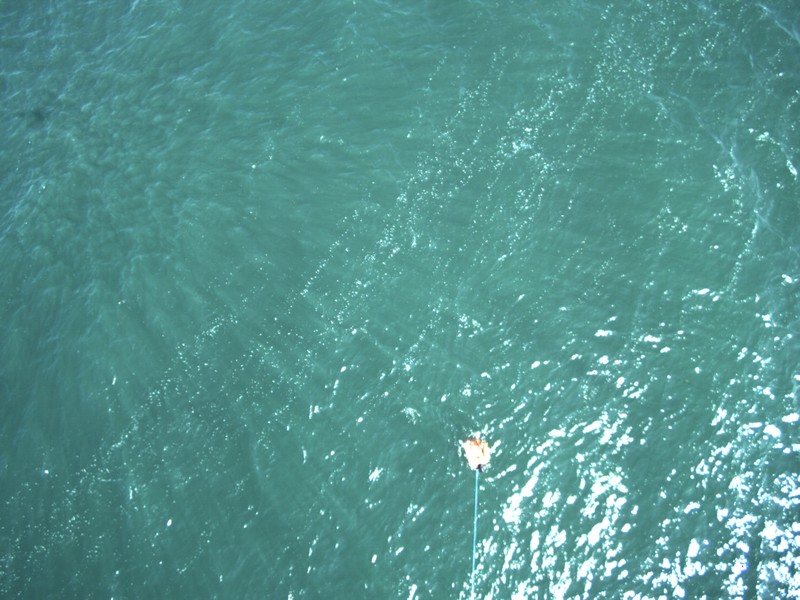} \\
            \dslab{NIR} & \includegraphics[width=0.15\textwidth]{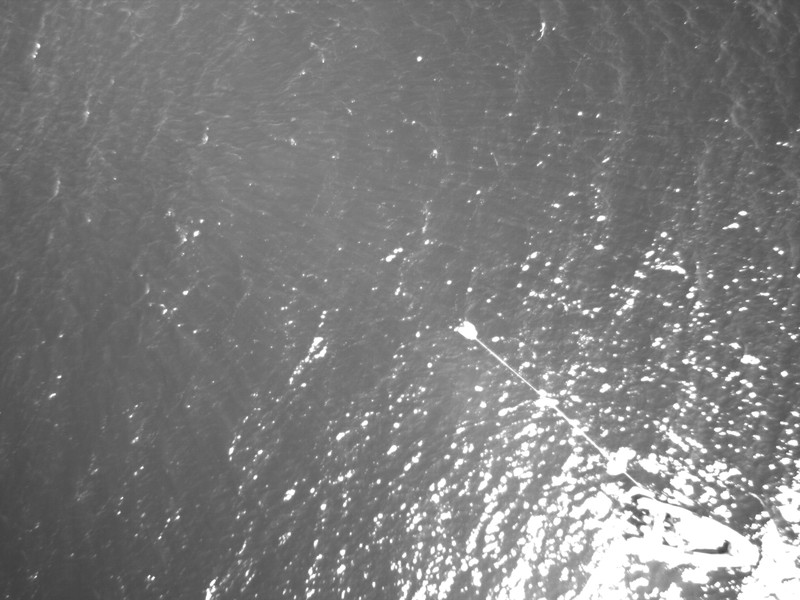} & \includegraphics[width=0.15\textwidth]{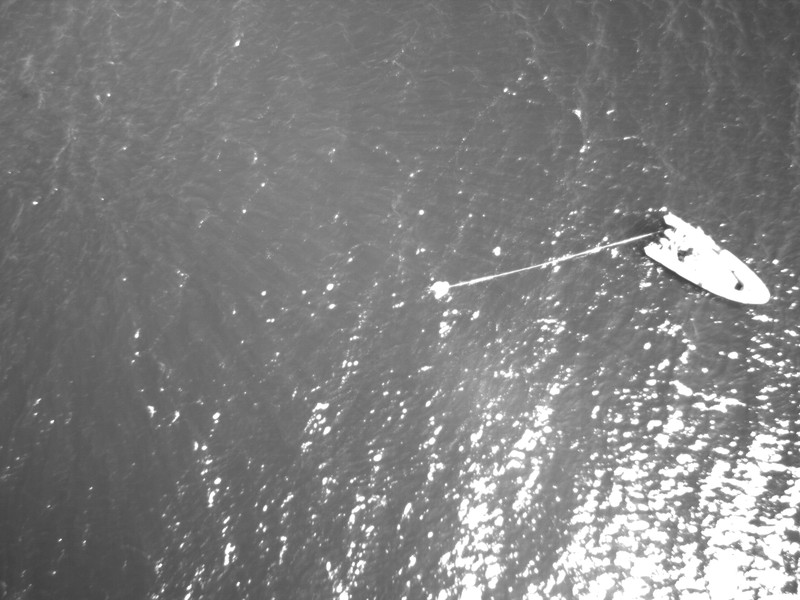} & \includegraphics[width=0.15\textwidth]{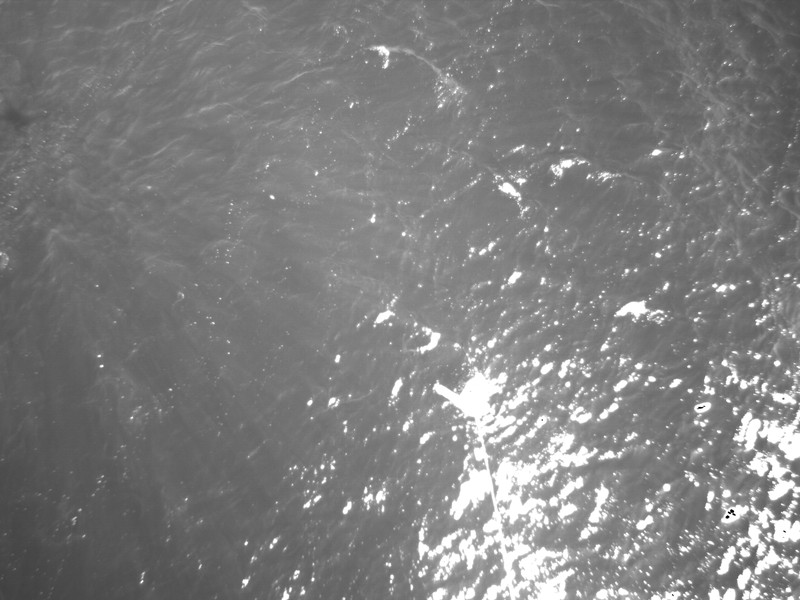} & \includegraphics[width=0.15\textwidth]{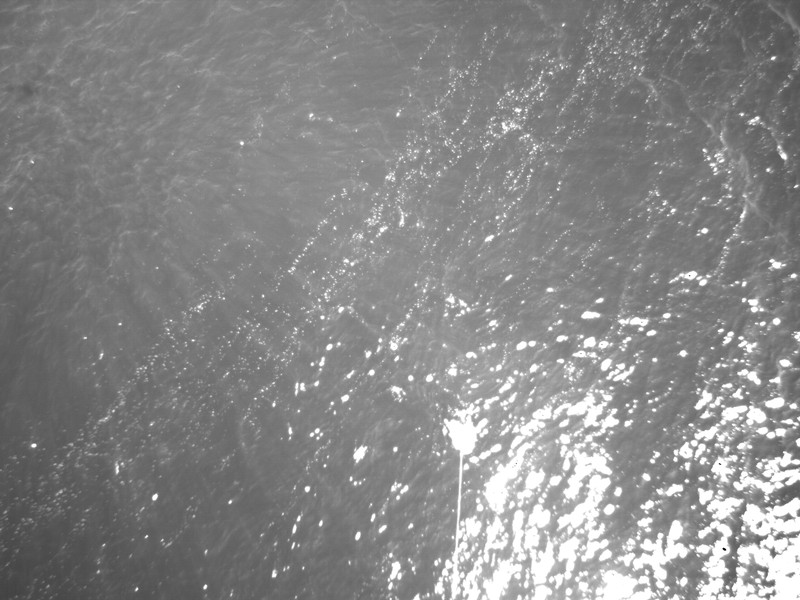} \\
            \dslab{TIR} & \includegraphics[width=0.15\textwidth]{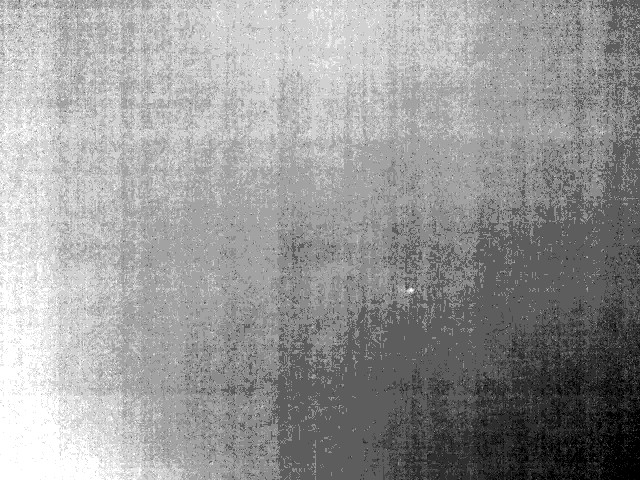} & \includegraphics[width=0.15\textwidth]{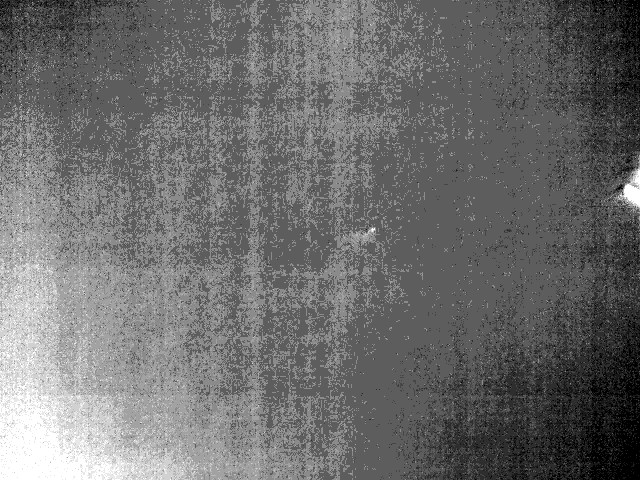} & \includegraphics[width=0.15\textwidth]{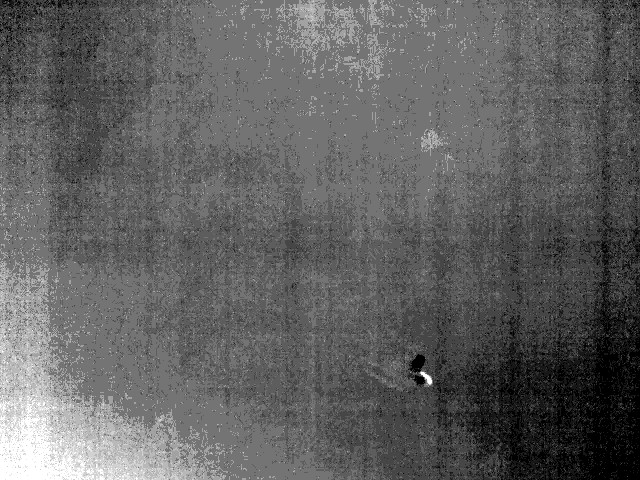} & \includegraphics[width=0.15\textwidth]{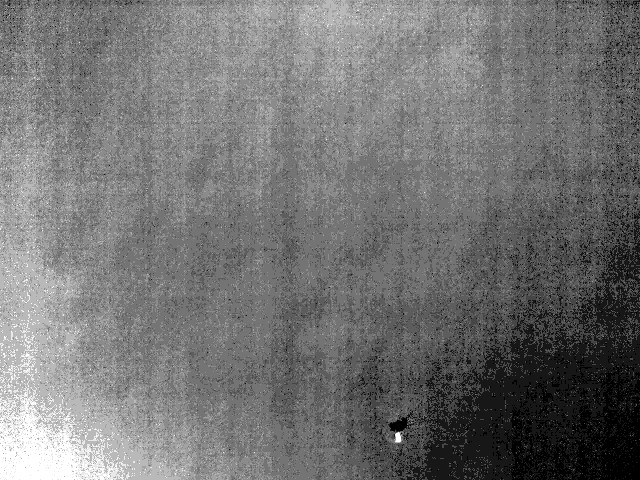} \\
        \end{tabular}
        \caption{Representative synchronized RGB, NIR, and TIR images from the dataset. (a) Sea-only scenes with varying water backgrounds and illumination conditions. (b) Good illumination conditions, with the mannequin appearing warmer than the water in the first two TIR columns and cooler in the last two; a boat is visible in the final column. (c) Bad illumination conditions, with the same thermal contrast arrangement. TIR images are contrast-stretched between the 1st and 99$^{th}$ percentiles of image intensity for visualization. Differences in camera fields of view mean that some objects are not visible in all modalities.}
        \label{fig:dataset-samples}
    \end{figure*}

    \subsection{Data collection}
    \label{sec:data-collection}
    For the purpose of this expedition, a SAR mannequin with a switchable heated head is left floating on the water surface, and a UAV is manually operated at varying altitudes above the SAR mannequin to collect data under different observation conditions. Synchronized images from the RGB, NIR, and TIR cameras were recorded alongside the UAV's RTK positioning data. A base station is used to collect RTK from a static position, for post-processing. Over two days, a total of 19 flights were conducted, accumulating approximately 119 minutes of flight time and covering a distance of 34.2 km.

    The collected data were used to construct a multimodal dataset comprising 7{,}116 images per modality. Pre-annotations were extracted using the Segment Anything Model 3~\cite{Carion2025SAM3}, followed by manual inspection and correction using CVAT~\cite{cvat}. These annotations were subsequently transferred to the corresponding NIR images using the inter-camera transformations obtained from the extrinsic calibration of the sensor suite. The TIR images were annotated independently, as the mannequin's thermal head was not consistently activated during data collection, resulting in differences in target visibility. The RGB and NIR datasets contain 4{,}047 images without annotated objects and a total of 3{,}534 object annotations, comprising 2{,}831 swimmer and 703 boat instances. The TIR dataset contains 2{,}922 object annotations, consisting of 2{,}227 swimmer and $695$ boat instances. The dataset is publicly available at \url{https://github.com/DTU-IPL/mob-dataset}.

    In Figure~\ref{fig:dataset-samples}, we show some representative images from the collected dataset across all three sensing modalities, under different environmental and illumination conditions. Figure~\ref{fig:dataset-samples}(a) shows images without target annotations, illustrating the diversity of sea backgrounds, including deep water, shallow regions with visible seabed features, and varying levels of sunlight reflection. Figure~\ref{fig:dataset-samples}(b) shows images containing the SAR mannequin and, in some cases, a boat under good illumination conditions. The target has generally distinguishable features in the RGB and NIR images, but their appearance in the TIR images depends on whether the thermal head is on, and the thermal difference of the mannequin and the surrounding water. Figure~\ref{fig:dataset-samples}(c) illustrates more challenging conditions that are characterized by strong sun glare, which significantly reduces the visibility of the objects in the NIR images. Under these conditions, the targets remain more distinguishable in the RGB images, while the TIR images provide complementary information due to thermal contrast with varying target visibility.

    \subsection{Man-overboard detection}
    \label{sec:detection}
    Using the data that were collected, we train an object detector for the following expedition. For the detection of PIWs we employ YOLO11n, the lightweight nano variant of the YOLO11 object detection family \cite{yolo11}. YOLO11 is a single-stage object detector, designed to balance computational efficiency and detection accuracy, making it suitable for real-time applications. In this work, separate models are trained for the RGB and TIR modalities. Each camera stream independently generates detections that are subsequently associated into tracks. Tracks from both modalities are processed concurrently by the observation model module. Although NIR images were collected, models trained on them proved unreliable. Therefore, the NIR image stream was excluded from the detection pipeline.

    \subsubsection{Tiled inference}
    At high search altitudes, PIWs occupy only a small number of pixels in the acquired images. This poses a significant challenge for reliable detection. For example, a person floating on the sea surface with a projected area of 0.35~$\mathrm{m}^2$ occupies approximately 14 square pixels when observed from an altitude of 80~m using our RGB camera, with a native resolution of 1920$\times$1440 pixels and a field of view of 65.5$^\circ$$\times$51.5$^\circ$, after resizing the image to 640$\times$480 pixels for inference. 
    
    To address the challenges associated with small target detection, we use overlapping tiled inference, as in~\cite{Akyon2022SAHI}. Each frame is divided into 12 tiles arranged in a 4$\times$3 grid, with a stride of 448 pixels. Tiles in the last row and column are aligned with the image boundaries to ensure complete coverage. All tiles are processed as a single batch, with per-class non-maximum suppression (NMS) applied at an intersection-over-union (IoU) threshold of 0.7. Swimmer bounding boxes within 2 pixels of an internal tile edge are discarded. The overlap between tiles allows for such objects to be detected on the neighboring tiles. Finally, detections from all tiles are merged using a class-aware greedy NMS with an IoU threshold of 0.5. 
    
    \begin{table}[t]
        \centering
        \caption{Swimmer detection on the test split. Average precision (AP) is computed over all detections. P, R, TP and FP are counted at confidence $\geq$ 0.5 and IoU $\geq$ 0.5. RGB and TIR rows are scored against 372 and 337 annotations, respectively. The frames-per-second (FPS) values are computed on the onboard NVIDIA Jetson AGX Orin computer.}
        \label{tab:rgb_tir_comparison}
        \setlength{\tabcolsep}{3pt}
        \begin{tabular}{lccccccc}
            \hline
            \textbf{Model} & \textbf{AP$_{50}$} & \textbf{AP$_{50:95}$} & \textbf{P} & \textbf{R} & \textbf{TP} & \textbf{FP} & \textbf{FPS}\\
            \hline
            RGB (resized) & \textbf{0.990} & 0.828          & \textbf{0.956} & \textbf{1.000} & 372 & \textbf{17} & \textbf{64.7}\\
            RGB (tiled)   & 0.985          & \textbf{0.865} & \textbf{0.956} & \textbf{1.000} & 372 & \textbf{17} & 40.3\\ \hline
            TIR           & 0.930          & 0.638          & 0.906          & 0.884          & 298 & 31 & 58.9\\
            \hline
        \end{tabular}
    \end{table}

    \begin{table}[t]
    \centering
    \caption{Swimmer detection performance at different shrink factors $f$ for the resized and tiled pipelines. All 372 test swimmers are retained at each factor. Target sizes are reported in pixels. Precision (P), recall (R), and false positives (FP) are evaluated at confidence 0.5 and IoU 0.5.}
    \label{tab:shrink}
    \setlength{\tabcolsep}{3pt}
    \begin{tabular}{rrrlccccr}
    \hline
        & \multicolumn{2}{c}{\textbf{Swimmer size (px)}} & & & & & & \\
    \cline{2-3}
    $\boldsymbol{f}$ & \textbf{Native} & \textbf{Resized input} & \textbf{Pipeline} & \textbf{AP$_{50}$} & \textbf{AP$_{50:95}$} & \textbf{P} & \textbf{R} & \textbf{FP} \\
    \hline
    1  & 74.0 & 24.7 & Resized & \textbf{0.990} & 0.828 & 0.956 & 1.000 & 17 \\
        &      &      & Tiled   & 0.985 & \textbf{0.865} & 0.956 & 1.000 & 17 \\
    \noalign{\vskip 2pt}
    2  & 37.0 & 12.3 & Resized & 0.987 & 0.738 & \textbf{0.968} & 0.989 & \textbf{12} \\
        &      &      & Tiled   & \textbf{0.988} & \textbf{0.842} & 0.961 & \textbf{0.997} & 15 \\
    \noalign{\vskip 2pt}
    3  & 24.7 &  8.2 & Resized & 0.967 & 0.580 & \textbf{0.972} & 0.949 & \textbf{10} \\
        &      &      & Tiled   & \textbf{0.977} & \textbf{0.790} & 0.968 & \textbf{0.976} & 12 \\
    \noalign{\vskip 2pt}
    4  & 18.5 &  6.2 & Resized & 0.904 & 0.378 & 0.942 & 0.478 & 11 \\
        &      &      & Tiled   & \textbf{0.959} & \textbf{0.764} & \textbf{0.976} & \textbf{0.876} & \textbf{8} \\
    \noalign{\vskip 2pt}
    6  & 12.3 &  4.1 & Resized & 0.242 & 0.058 & 0.806 & 0.067 & 6 \\
        &      &      & Tiled   & \textbf{0.774} & \textbf{0.535} & \textbf{0.987} & \textbf{0.414} & \textbf{2} \\
    \noalign{\vskip 2pt}
    8  &  9.3 &  3.1 & Resized & 0.028 & 0.005 & 0.241 & 0.019 & 22 \\
        &      &      & Tiled   & \textbf{0.494} & \textbf{0.287} & \textbf{0.906} & \textbf{0.129} & \textbf{5} \\
    \noalign{\vskip 2pt}
    12 &  6.2 &  2.1 & Resized & 0.000 & 0.000 & 0.000 & 0.000 & 16 \\
        &      &      & Tiled   & \textbf{0.457} & \textbf{0.188} & \textbf{0.893} & \textbf{0.067} & \textbf{3} \\
    \hline
    \end{tabular}
    \end{table}

    \begin{figure}[t]
    \centering
    \includegraphics[width=\columnwidth]{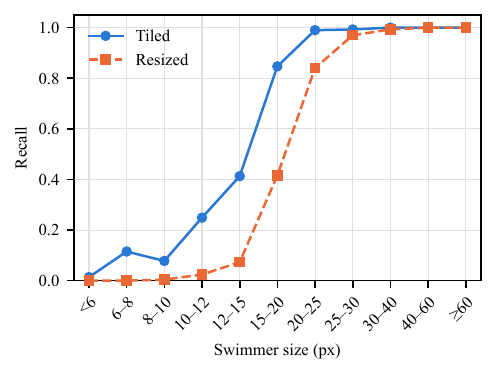}
    \caption{Swimmer detection recall as a function of target size for resized and tiled inference. Target size is defined as the square root of the bounding-box area in native image pixels. Results are aggregated across all shrink factors, with recall evaluated at confidence and IoU thresholds of 0.5. Resized inference reduces the target dimensions by a factor of three, whereas tiled inference preserves the native resolution.}
    \label{fig:recall-size}
    \end{figure}

    \begin{figure*}[t]
        \centering
        \begin{minipage}[t]{0.495\textwidth}
            \centering
            \includegraphics[width=\linewidth]{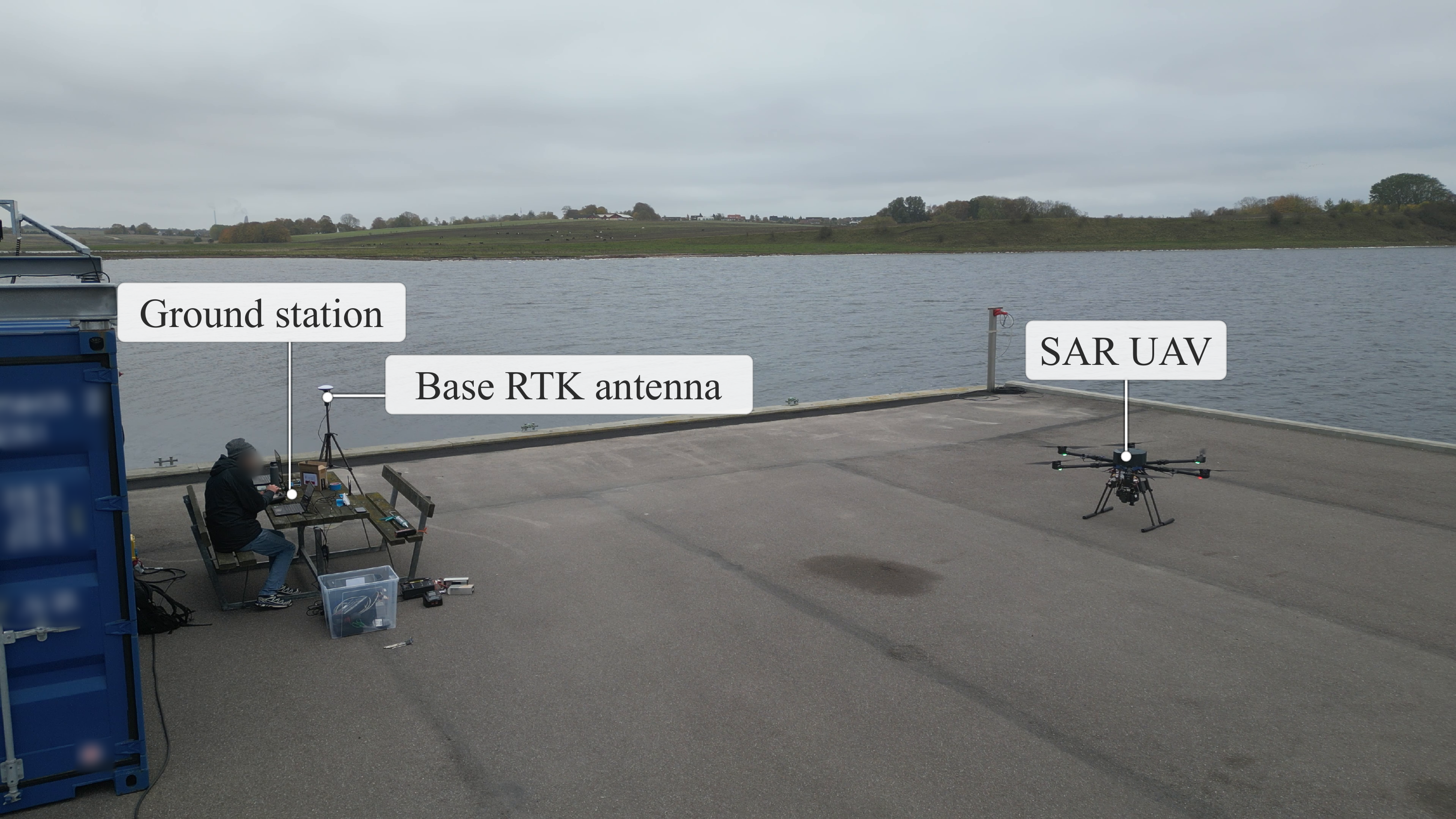}\\[2pt]
            {\small (a)}
        \end{minipage}\hfill
        \begin{minipage}[t]{0.495\textwidth}
            \centering
            \includegraphics[width=\linewidth]{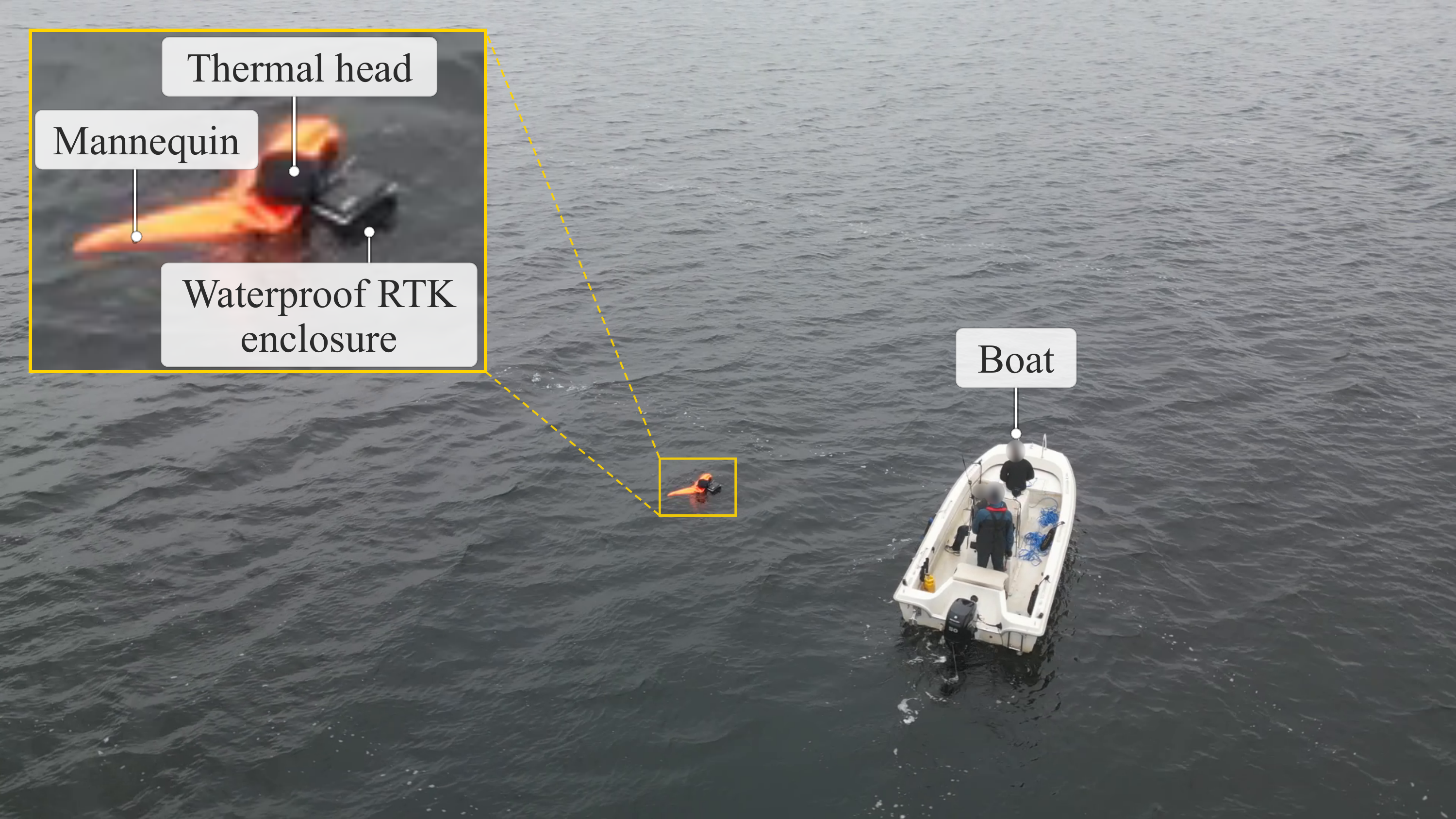}\\[2pt]
            {\small (b)}
        \end{minipage}\\[6pt]
        \begin{minipage}[t]{0.495\textwidth}
            \centering
            \includegraphics[width=\linewidth]{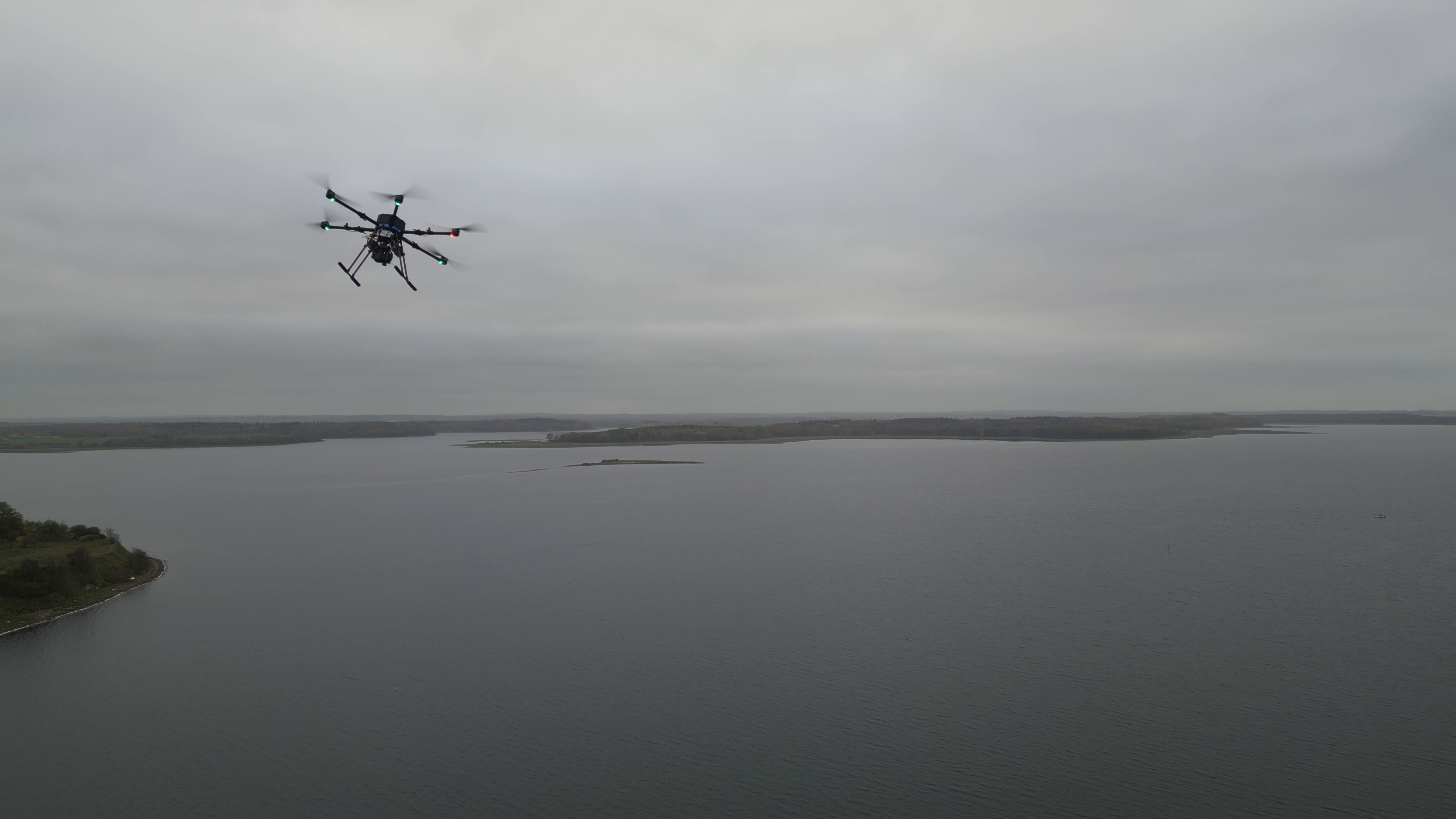}\\[2pt]
            {\small (c)}
        \end{minipage}\hfill
        \begin{minipage}[t]{0.495\textwidth}
            \centering
            \includegraphics[width=\linewidth]{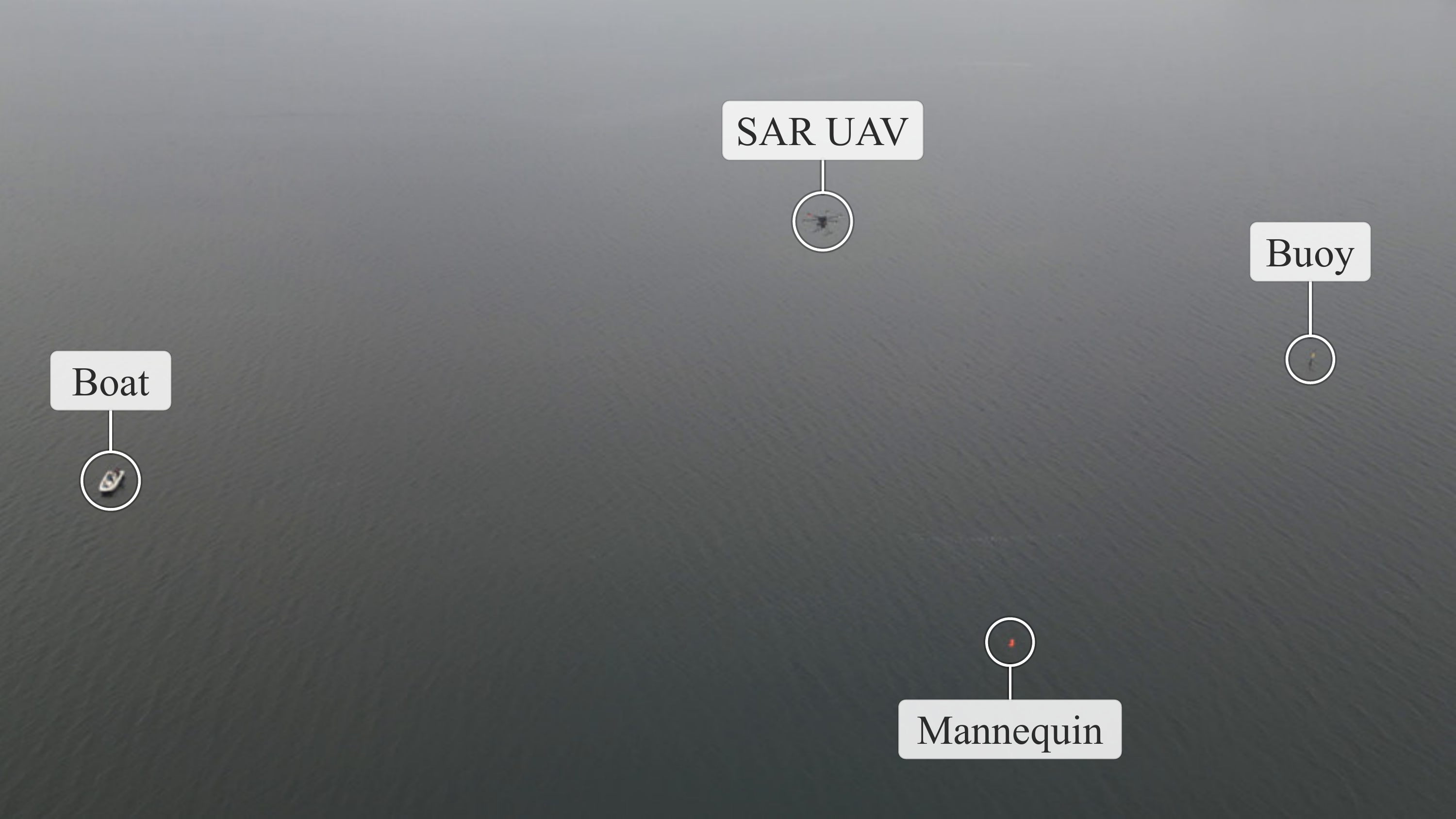}\\[2pt]
            {\small (d)}
        \end{minipage}
        \caption{Experimental setup and field operations during Expedition~2. (a) SAR UAV at the takeoff site, with the ground control station and base RTK antenna used for mission monitoring and post-processing. (b) Deployment of the mannequin from the boat, with an inset showing its heated head and waterproof RTK GNSS enclosure. (c) SAR UAV in flight over the experimental area. (d) Aerial view of the UAV near the mannequin during target verification, with the deployment boat and a nearby buoy also visible.}
        \label{fig:exp2-setup}
    \end{figure*}

    \subsubsection{Training}
    The RGB detection model is trained in two stages. In the first stage, the model is initialized with COCO-pretrained weights~\cite{Lin2014COCO} and trained on the SeaDronesSee dataset~\cite{SeaDronesSee}, a large-scale maritime benchmark developed to support object detection in SAR applications. Training is performed using all 8{,}930 images from the official training split, resized to an input resolution of 640 pixels.

    In the second stage, the model is fine-tuned using a combination of our collected data and selected images from SeaDronesSee. Our dataset contributes 9{,}590 tiles of 640$\times$640 pixels extracted at native resolution, of which 4{,}795 contain at least one annotated object and an equal number contain only background. Additionally, 4{,}399 SeaDronesSee images are selected based on the UAV altitude during acquisition and included as resized frames. Our collected dataset is divided into training, validation, and test subsets using a 70/15/15 split, with the validation subset used to monitor the fine-tuning process.

    The TIR detection model is trained in a single stage using only the thermal images collected during Expedition~1. As with the RGB model, we employ YOLO11n initialized with COCO-pretrained weights. The TIR images are processed at their native resolution, without requiring resizing or tiling. The dataset follows the same 70/15/15 split as the RGB dataset, with corresponding images assigned to the same subsets to maintain consistency across modalities.

    All training stages of the RGB model use AdamW optimizer~\cite{Loshchilov2019AdamW} with a weight decay of 5$\times$10$^{-4}$ and a linear learning rate decay schedule. The initial learning rate is set to 10$^{-3}$ for the pretraining and 10$^{-4}$ for the fine-tuning, with batch sizes $16$ and $8$, respectively. Data augmentation includes mosaic augmentation~\cite{Bochkovskiy2020YOLOv4}, horizontal flipping, random scaling, translation, and HSV adjustments. For each training stage, the checkpoint achieving the highest validation AP$_{50:95}$ is selected for evaluation. The TIR model is trained using the same hyperparameters as the first training stage of the RGB model.

    \subsubsection{Results}
    Table~\ref{tab:rgb_tir_comparison} summarizes the swimmer detection performance and inference throughput of the RGB and TIR models on the respective test splits. Both RGB inference pipelines achieve perfect recall at the selected confidence and IoU thresholds. The tiled inference RGB model achieves a higher AP$_{50:95}$ than the resized inference model, showing better localization performance. All three configurations achieve inference speeds that exceed the cameras' frame rates of 30 Hz on the onboard companion computer.

    To evaluate the robustness of the RGB detection pipelines to decreasing target sizes, images from the test set are downscaled by different shrink factors and combined into mosaics of fixed resolution. Table~\ref{tab:shrink} presents the detection performance of both inference approaches at each shrink factor. At $f=1$, both pipelines achieve perfect recall, with AP$_{50}$ values of 0.990 and 0.985 for resized and tiled inference, respectively. As the shrink factor increases, detection performance decreases for both approaches, but tiled inference performance degrades considerably slower. This difference becomes particularly pronounced at $f=4$, where tiled inference achieves a recall of 0.876 compared with 0.478 for resized inference. At $f=6$, the difference increases further, with recall values of 0.414 and 0.067 for the tiled and resized inference models, respectively. Figure~\ref{fig:recall-size} illustrates the relationship between target size and recall, showing that tiled inference consistently outperforms resized inference for smaller targets. These results demonstrate the advantage of preserving the native image resolution when detecting small objects, supporting the use of tiled inference in high-altitude maritime SAR operations.

\begin{figure*}[t]
        \centering
        \setlength{\tabcolsep}{2pt}
        \begin{tabular}{@{}ccc@{}}
            \includegraphics[width=0.325\textwidth]{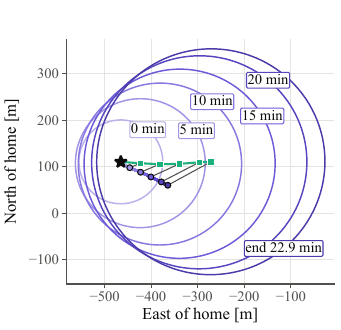} & \includegraphics[width=0.325\textwidth]{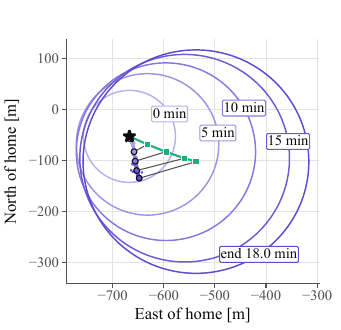} & \includegraphics[width=0.325\textwidth]{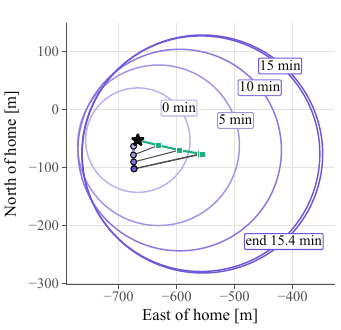} \\
            \footnotesize (a) & \footnotesize (b) & \footnotesize (c) \\[4pt]
            \includegraphics[width=0.325\textwidth]{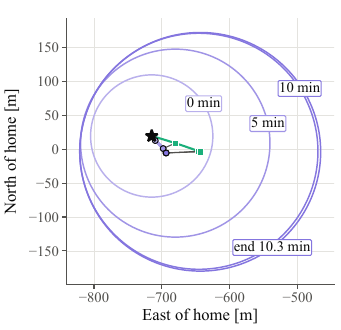} & \includegraphics[width=0.325\textwidth]{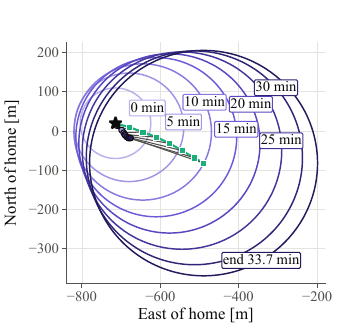} & \includegraphics[width=0.325\textwidth]{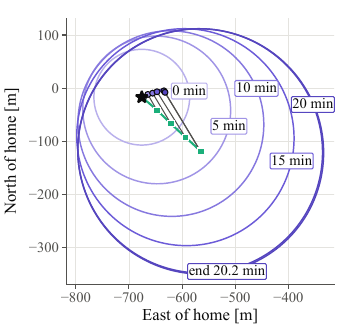} \\
            \footnotesize (d) & \footnotesize (e) & \footnotesize (f) \\
        \end{tabular}\\[2pt]
        \includegraphics[width=\textwidth]{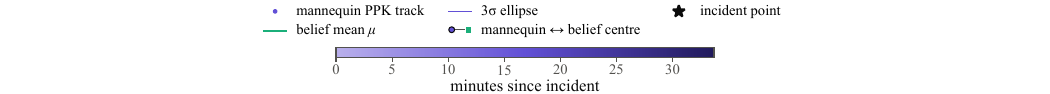}
        \caption{Recorded mannequin trajectories and EKF-predicted $3\sigma$ search regions for six experiments, with panels (a)-(f) corresponding to Experiments 1-6. Colors indicate elapsed time since the incident, while connecting lines show the displacement between recorded mannequin positions and the corresponding predicted belief means.}
        \label{fig:drift-model-paths}
    \end{figure*}

\section{EXPEDITION 2: FULL PIPELINE EXPERIMENTS (OCTOBER 2026)}
\label{sec:expedition2}

The second expedition was conducted during the period 26-30 October 2026 at Roskilde Fjord. Having proven the detection capabilities of the system, the objectives of this expedition were to validate the drift model under real-world conditions and to evaluate the performance of the fully autonomous SAR pipeline through repeated field experiments. Figure~\ref{fig:exp2-setup} presents the experimental setup along with different stages of the search mission. 

Each experiment was conducted by deploying a mannequin at a known position and time, simulating a reported MOB incident, and allowing it to drift freely in the water. After several minutes, the autonomous SAR mission was initiated, and the UAV executed the complete pipeline described in the previous sections to search for the mannequin. Once a mannequin track was validated, the UAV initiated a new search mission without returning to its takeoff location, simulating a more delayed initialization of the search. This procedure enabled multiple experiment runs to be conducted within a single flight, without requiring the UAV to land and restart the mission. 

The UAV used the RGB detection model described in Section~\ref{sec:expedition1}-\ref{sec:detection} to detect the mannequin in the water. The detector confidence scores were calibrated using Platt scaling, as described in Section~\ref{sec:belief}-\ref{sec:belief_node}. The calibration was fitted on the validation set and evaluated on the test set from the data collected during Expedition 1. The resulting prior-corrected parameters were $a=2.2521$ and $b=-0.0946$, which were kept fixed throughout Expedition 2 without recalibration using the newly collected data.

Both the UAV and the mannequin were equipped with RTK modules to record their positions throughout the experiments. A stationary RTK base station collected reference measurements for post-processing and correction of the recorded position data. The corrected post-processed kinematic (PPK) trajectories served as ground truth for the following evaluations, and were not used by the autonomous SAR pipeline during the experiments.

The collected data were used for two main evaluations. First, the recorded mannequin trajectories were used to evaluate the drift model and the EKF-based search area prediction method by comparing the predicted drift against the ground-truth trajectories. Second, the recorded UAV and mannequin trajectories, together with the RGB detections and mission logs, were used to evaluate the performance of the complete autonomous SAR pipeline.

    \begin{table*}[t]
        \centering
        \caption{Summary of the six field experiments, including the time between mannequin deployment and mission initialization, environmental conditions, UAV flight duration and distance, time from search start to the first validation trigger ($T_0$), and target validation results. Wind and current values are given as speed and direction. TP and FP denote true-positive and false-positive validation triggers, respectively. The validation step was disabled for Experiment~5. }
        \label{tab:experiments}
        \small
        \begin{tabular}{lrccrrrrrr}
            \hline
            Experiment & $t_{\mathrm{inc}}$(s) & Wind (m/s, $^\circ$) & Currents (m/s, $^\circ$)
            & Flight time (min) & Distance (km) & $T_0$ (s) & Triggers & TP & FP \\
            \hline
            1 &  600 & 4.3, 295 & 0.02, 80  & 12.1 & 4.94 & 86.6 & 5 & 4 & 1 \\
            2 &  180 & 4.4, 331 & 0.03, 90  & 14.2 & 6.16 &  2.1 & 6 & 6 & 0 \\
            3 &  180 & 3.0, 322 & 0.02, 90  & 11.7 & 4.62 &  1.0 & 3 & 3 & 0 \\
            4 &  180 & 3.5, 335 & 0.02, 90  &  6.9 & 1.58 &  2.2 & 3 & 3 & 0 \\
            5 & 1200 & 3.2, 327 & 0.02, 90  & 13.4 & 6.16 & 97.3 & 3 & 3 & 0 \\
            6 &  600 & 3.3, 311 & 0.02, 130 & 10.1 & 4.21 & 52.7 & 4 & 4 & 0 \\
            \hline
            Total & & & & 68.4 & 27.67 & & 24 & 23 & 1 \\
            \hline
        \end{tabular}
    \end{table*}

    \subsection{Man-overboard drift model evaluation}
    \label{sec:man-overboard-drift-evaluation}
    The MOB EKF drift model was evaluated using data from six experiments. Meteorological data were collected from the Danish Meteorological Institute (DMI) Open Data API~\cite{DMI2026OpenDataAPI}. During the experiments, the mannequin was allowed to drift freely, while the rescue boat remained away from the experimental area to avoid influencing its movement.

    Figure~\ref{fig:drift-model-paths} compares the recorded mannequin trajectories with the EKF-predicted search regions for the six experiments. The mannequin positions were post-processed using RTK measurements from the stationary base station to obtain ground-truth trajectories. The experiments lasted between 10 and 35 minutes.

    Across all six experiments, the recorded mannequin positions remained within the predicted $3\sigma$ search regions. Although the predicted belief means deviated from the observed trajectories, the predicted uncertainty regions expanded over time and continued to contain the mannequin positions.

    \subsection{Full pipeline evaluation}
    \label{sec:pipeline-evaluation}
    The complete system pipeline is evaluated using the same six experiments presented in Section~\ref{sec:expedition2}-\ref{sec:man-overboard-drift-evaluation}. Between experiments, the mannequin is recovered and redeployed at a different location to initiate a new drift trajectory. All search missions are conducted at an altitude of 80~m, which corresponds to a camera footprint of approximately 103$\times$77~m and a projected PIW area of approximately 120 square pixels in the native RGB images. This altitude provides a compromise between target detectability and the spatial coverage of individual planning nodes. When a target track is validated, the UAV initiates a new search mission without returning to its takeoff location. This procedure reduces the time spent on landing and takeoff, allowing more experiments to be conducted within the available flight time.

    \begin{figure}[t]
        \centering
        \includegraphics[width=\columnwidth]{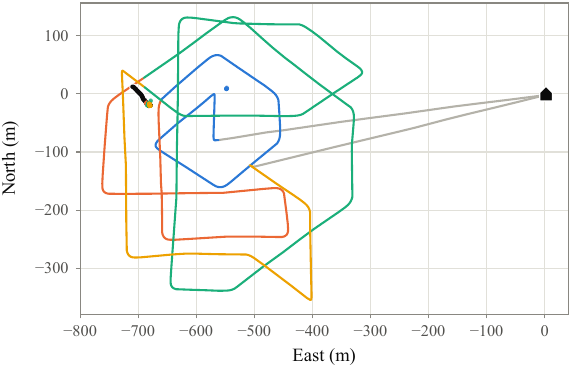}\\
        \footnotesize (a)\\[4pt]
        \begin{minipage}[c]{0.64\columnwidth}
            \centering
            \includegraphics[width=\linewidth]{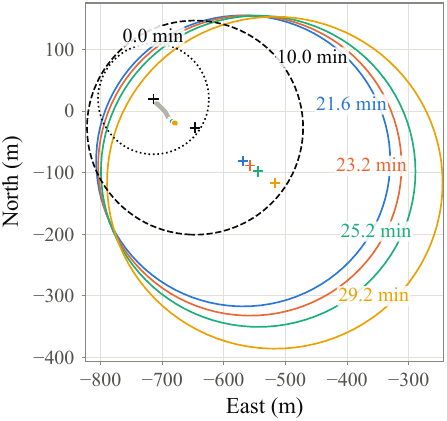}\\
            \footnotesize (b)
        \end{minipage}%
        \hfill
        \begin{minipage}[c]{0.34\columnwidth}
            \centering
            \includegraphics[width=\linewidth]{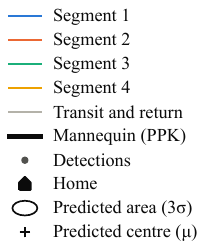}
        \end{minipage}
        \caption{Representative results from Experiment~5. (a) Full UAV trajectory, showing the transit from home to the predicted search area and the four search segments delimited by successive detection triggers. (b) Evolution of the predicted search area over time, shown as $3\sigma$ confidence ellipses and their corresponding predicted centers at the start of each search segment. The mannequin PPK position, individual detections, and home position are also indicated in both.}
        \label{fig:experiment5}
    \end{figure}

    Table~\ref{tab:experiments} summarizes the six field experiments that were conducted to evaluate the complete SAR pipeline. The time between the deployment of the mannequin and the initiation of the search mission $t_{\mathrm{inc}}$ was between 3 and 20 minutes, allowing the mannequin to drift for different periods before the search began. Individual search missions lasted between 6.9 and 14.2 minutes, covering distances from 1.58 to 6.16~km. Across all six experiments, the UAV accumulated 68.4 minutes of autonomous search operations and traveled a total distance of 27.67~km. During these experiments, the system recorded a total of 24 validation triggers, of which 23 were True Positives (TP) and one was a False Positive (FP). 

    \subsubsection{Representative experiment}
    Figure~\ref{fig:experiment5} presents Experiment~5, which had the longest time between the incident and mission initialization, to showcase the behavior of the complete pipeline over a full flight. For this experiment, the target validation step was disabled, allowing the search to continue after each detection trigger. The UAV initially traveled 572~m to the center of the predicted search area, beginning the search 21.6 minutes after the incident. Each time the maximum posterior probability exceeded the threshold of 0.5, a trigger was recorded and the UAV continued the mission. During the flight, the mannequin triggered a detection three times, after 97.3, 217.2, and 456.7~s of search, dividing the trajectory into four search segments, as shown in Figure~\ref{fig:experiment5}(a). This demonstrates that the planner can revisit previously searched regions as the belief distribution evolves.

    Throughout the flight, a total of 635 detections were associated with confirmed tracks, of which 619 corresponded to the mannequin and were located within 8.0~m of its PPK position, with a median geolocation error of 1.6~m. The remaining 16 detections corresponded to a stationary buoy, approximately 140~m from the mannequin, which was incorrectly classified as a PIW during the first search segment, and are shown in Figure~\ref{fig:miss-detections}(b). However, these detections did not produce sufficient evidence to trigger a confirmed detection. The three mannequin-related triggers occurred at distances of 1.1, 15.8, and 4.7~m from its actual position. These distances reflect the centers of the corresponding belief cells, with dimensions of 31.8$\times$23.8~m, rather than the horizontal accuracy of the individual detections.

    \begin{table}[t]
        \centering
        \caption{Horizontal geolocation errors of PIW detections relative to the mannequin's PPK position. Only detections from tracks that led to validation triggers are presented.}
        \label{tab:geolocation}
        \small
        \begin{tabular}{lrrrr}
        \hline
        Experiment & Detections & Median (m) & P95 (m) & RMSE (m) \\
        \hline
        1 &  559 & 2.0 & 4.1 & 2.4 \\
        2 & 1217 & 2.5 & 5.5 & 3.0 \\
        3 &  483 & 1.3 & 2.4 & 1.5 \\
        4 & 2062 & 1.3 & 2.2 & 1.4 \\
        5 &  317 & 2.1 & 5.5 & 2.8 \\
        6 &  375 & 1.0 & 3.1 & 1.8 \\
        \hline
        All flights  & 5013 & 1.5 & 4.2 & 2.1 \\
        \hline
        \end{tabular}
    \end{table}

    \subsubsection{Geolocation accuracy}
    To evaluate the geolocation accuracy of the observation model, all PIW detections that triggered validations, with confidence scores above 0.5, were projected onto the sea surface using the UAV's onboard state estimates and the method described in Section~\ref{sec:belief}-\ref{sec:observation_model_node}. The estimated positions were then compared with the corresponding PPK positions of the mannequin. Across the six experiments, a total of 5{,}086 detections contributed to track validations, out of which 5{,}013 were located within 12.3~m of the mannequin. The remaining 73 detections belonged to a single track corresponding to a boat that was present in the search area, which produced the one false positive track. These detections are shown in Figure~\ref{fig:miss-detections}(a), but are excluded from the following analysis. 
    
\begin{figure}[t]
        \centering
        \setlength{\tabcolsep}{1pt}
        \begin{tabular}{@{}cc@{}}
            \footnotesize Experiment 1 & \footnotesize Experiment 2 \\
            \includegraphics[width=0.49\columnwidth]{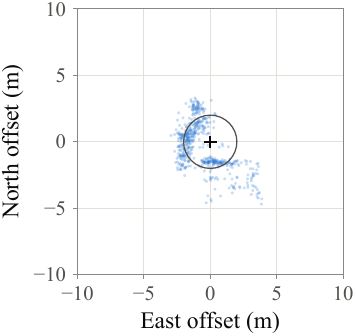} & \includegraphics[width=0.49\columnwidth]{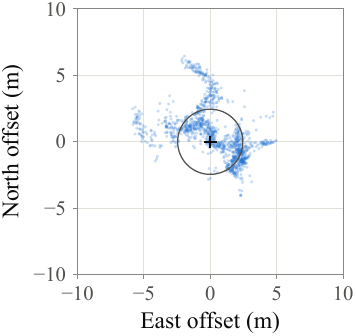} \\[3pt]
            \footnotesize Experiment 3 & \footnotesize Experiment 4 \\
            \includegraphics[width=0.49\columnwidth]{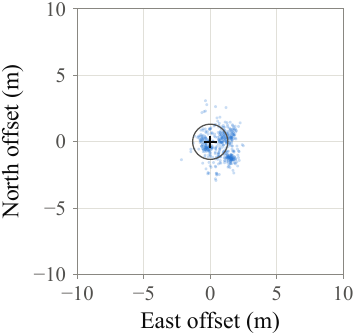} & \includegraphics[width=0.49\columnwidth]{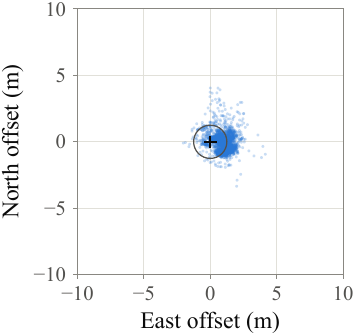} \\[3pt]
            \footnotesize Experiment 5 & \footnotesize Experiment 6 \\
            \includegraphics[width=0.49\columnwidth]{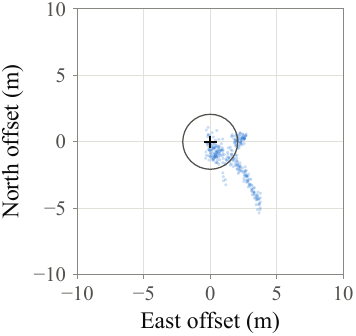} & \includegraphics[width=0.49\columnwidth]{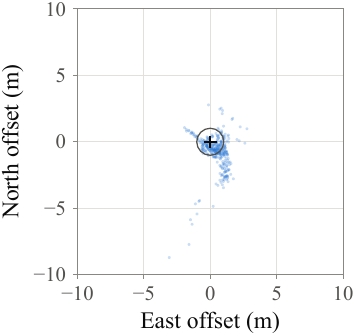} \\
        \end{tabular}\\[3pt]
        \includegraphics[width=\columnwidth]{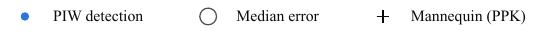}
        \caption{Horizontal geolocation errors of PIW detections from tracks that triggered validation, relative to the mannequin's PPK position, shown in the East-North plane for each experiment.}
        \label{fig:geolocation}
    \end{figure}

    The results are summarized in Table~\ref{tab:geolocation}. Across all experiments, the median horizontal error was 1.5~m, with a root mean square error (RMSE) of 2.1~m and a 95$^{th}$ percentile of 4.2~m. These errors are relatively small compared to the camera footprint at the operating altitude. The mean positioning offset was 0.6~m east and 0.1~m south, indicating that the errors were characterized primarily by dispersion rather than systematic bias. This can also be seen in Figure~\ref{fig:geolocation}, where we show the detection errors for all experimental flights. 

\section{DISCUSSION}
\label{sec:discussion}

    \subsection{EKF drift model}
    \label{sec:discussion-filter} 
    In Section~\ref{sec:expedition2}-\ref{sec:man-overboard-drift-evaluation}, we evaluate the performance of the EKF-based drift prediction model under real-world conditions. The environmental conditions during the experiments are summarized in Table~\ref{tab:experiments}. Wind speeds ranged from 3.0 to 4.4~m/s, corresponding to a gentle breeze on the Beaufort scale, while sea currents were relatively weak, with velocities ranging from 0.02 to 0.03~m/s. In all six experiments, the mannequin remained within the predicted confidence region throughout the search, indicating that the EKF provided reliable drift predictions under the encountered environmental conditions. However, these experiments were conducted under relatively mild weather conditions. Further field experiments under stronger winds and currents are necessary to assess the robustness of the drift prediction model in more challenging maritime environments.

    \subsection{Man-overboard detection}
    \label{sec:discussion-detection}
    During Expedition~2, only the RGB detection model was used for the autonomous SAR missions. The tiled RGB inference pipeline demonstrated sufficient detection performance under the expected experimental conditions, as all experiments were conducted during daylight. As illustrated in Figure~\ref{fig:dataset-samples}, NIR images exhibited reduced target visibility under strong sunlight reflections, making this modality less suitable for the encountered conditions.

    \begin{table}[t]
        \centering
        \caption{Post-processed validation results of the combined RGB and TIR detection pipeline across the six field experiments. TP and FP denote true-positive and false-positive validation triggers, respectively.}
        \label{tab:rgb_tir_combination}
        \small
        \begin{tabular}{lccc}
            \hline
            Experiment & Triggers & TP & FP \\
            \hline
            1 &  7 & 4 & 3 \\
            2 &  6 & 6 & 0 \\
            3 &  3 & 3 & 0 \\
            4 &  3 & 3 & 0 \\
            5 &  3 & 3 & 0 \\
            6 &  4 & 4 & 0 \\
            \hline
            Total & 26 & 23 & 3 \\
            \hline
        \end{tabular}
    \end{table}

    To investigate whether thermal imagery could improve detection performance, we retrospectively replayed the Robot Operating System 2 (ROS2) bag recordings collected during Expedition~2, using both the RGB and TIR detectors. Each model independently generated detections and tracks, which were processed concurrently by the belief node. The results of the combined pipeline are summarized in Table~\ref{tab:rgb_tir_combination}. Compared to the RGB-only configuration, the number of validation triggers increased by 2, both of which were false positives. Furthermore, the TIR tracks alone did not produce any validation triggers. At an operational altitude of 80~m, the mannequin occupies only a small number of pixels in the low-resolution TIR images, limiting the detector's performance. This is consistent with the degradation observed for the resized RGB inference pipeline at small target sizes. Under the evaluated conditions, incorporating the TIR detector would not improve target validation performance.

    \subsection{Handling false-positive detections} 
    \label{sec:miss-detections}
    The onboard detection model may incorrectly classify other objects on the sea surface as PIWs. To reduce the influence of false-positive detections, only tracks containing more than three associated detections within an observation interval are incorporated into the spatial belief. As described in Section~\ref{sec:belief}-\ref{sec:belief_node}, the median confidence score of each track is converted into a likelihood ratio using prior-corrected Platt scaling. This likelihood ratio is then used to update the accumulated evidence of the corresponding belief cells, weighted by the detection probability. High-confidence tracks can increase the probability of target presence and low-confidence tracks provide weaker or negative evidence.

\begin{figure}[t]
        \centering
        \includegraphics[width=\columnwidth]{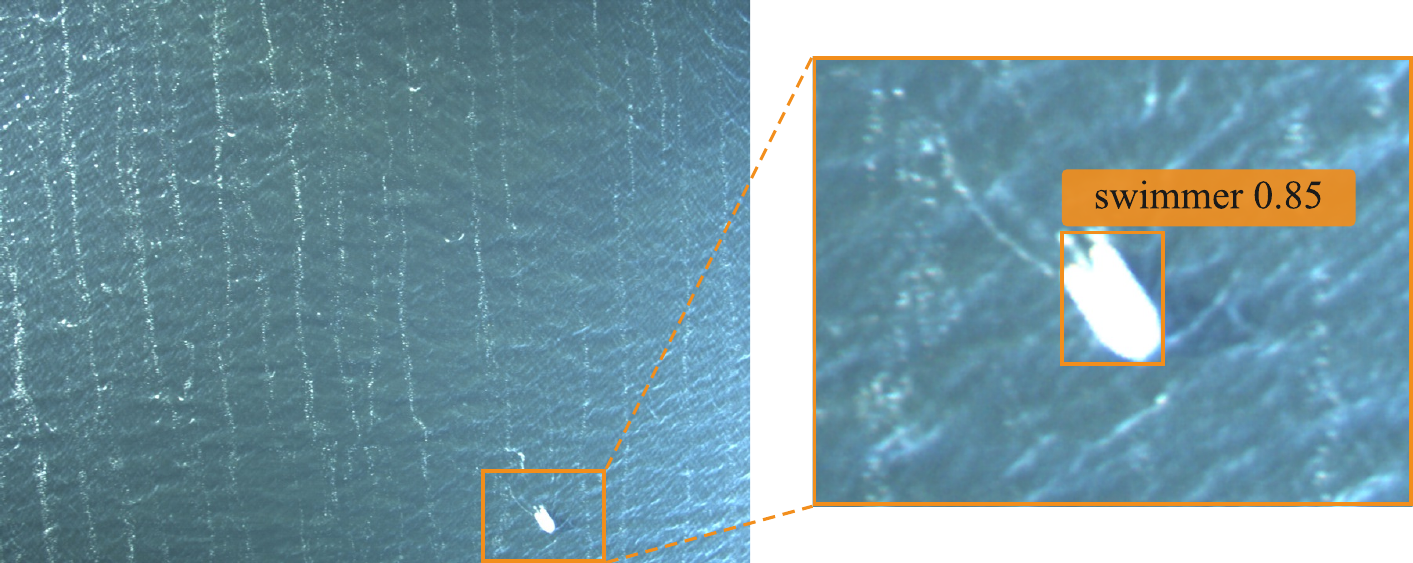}\\
        \footnotesize (a)\\[4pt]
        \includegraphics[width=\columnwidth]{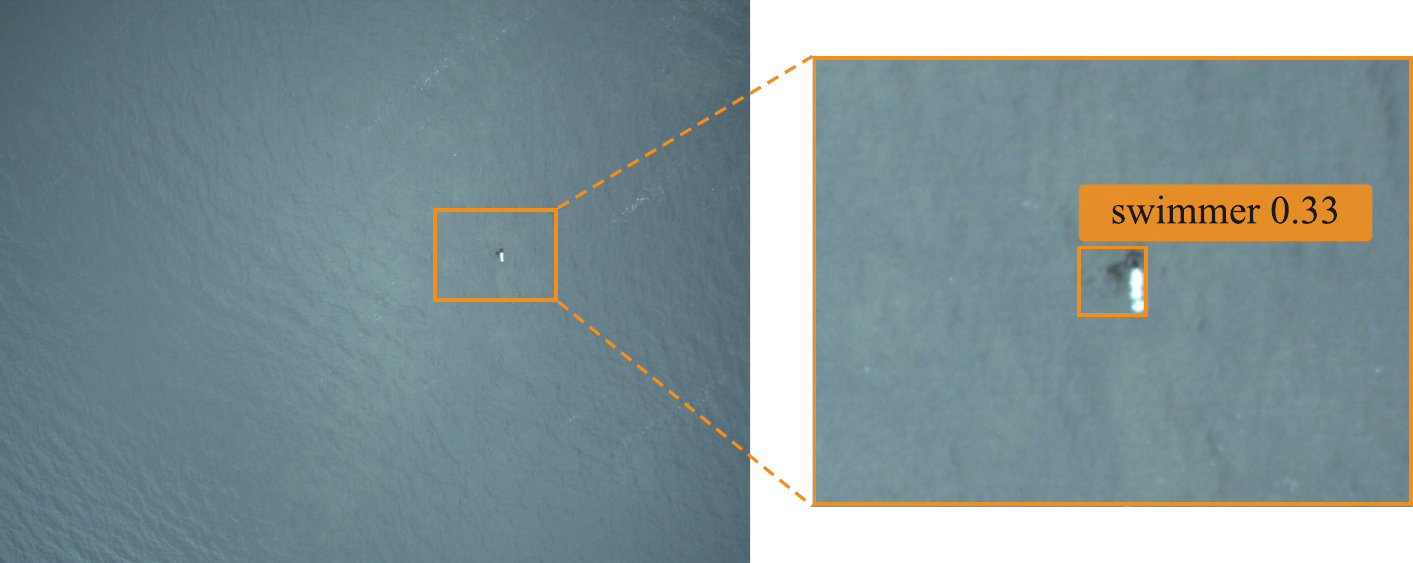}\\
        \footnotesize (b)
        \caption{False-positive swimmer detections from Expedition~2. Left: full RGB frame, with the zoomed region outlined. Right: zoomed view of the outlined region, with the detection and its confidence score. (a)~An overexposed boat detected with high confidence, which triggered the validation procedure. (b)~A buoy detected with low confidence, which never triggered validation.}
        \label{fig:miss-detections}
    \end{figure}

    Figure~\ref{fig:miss-detections} shows two cases of false-positive detections observed during the field experiments. In the first case, a boat was incorrectly classified as a swimmer. The camera's automatic exposure adjustment resulted in an overexposed image, obscuring the boat's visual features and making it resemble the mannequin under similar conditions. The resulting detections accumulated sufficient evidence to trigger a false-positive validation. In the second case, a buoy was incorrectly classified as a swimmer. However, the associated confidence scores were low, and the accumulated evidence was insufficient to increase the posterior probability above the validation trigger threshold.

    \subsection{Validation limitations}
    \label{sec:discussion-limitations}
    In this work, we presented and evaluated a complete pipeline for autonomous SAR of MOB incidents. The current validation procedure requires the UAV to hover above a detected target track and accumulate evidence to determine whether it corresponds to a PIW. However, false-positive detections may persist when the UAV remains at a constant altitude, as the target's visual appearance and scale remain the same. This limits the ability of the validation process to distinguish between actual PIWs and other objects on the sea surface. To address this limitation, future work will focus on developing a dedicated inspection node that autonomously approaches detected targets and adjusts the observation geometry to obtain more informative images, enabling more reliable confirmation of human presence.

\section{CONCLUSIONS}
\label{sec:conclusions}
In this work, we presented and evaluated an autonomous UAV system for short-horizon SAR operations following MOB incidents. The system integrates wind and current drift prediction modeling, probabilistic path planning, onboard PIW detection, and autonomous target validation into a unified framework. By continuously updating the spatial belief using visual observations, the UAV adapts its search to the predicted drift of the victim and the accumulated evidence from previously searched regions.

The system was developed and evaluated during two field expeditions, accumulating 187.4~minutes of flight time, comprising 119~minutes of manual data collection and 68.4~minutes of autonomous search operations. Across both expeditions, the UAV covered a total distance of 61.87~km. The first expedition focused on collecting a multimodal dataset and developing the detection models, while the second evaluated the autonomous search pipeline in real maritime conditions. The system successfully detected the mannequin in all six experiments and autonomously validated its presence in the five experiments where target validation was enabled. In total, 24 detection triggers were recorded, of which 23 corresponded to the mannequin and one was a false positive. Excluding Experiment 5, where validation was disabled to allow continuous searching, 20 of the 21 completed validations were correct, corresponding to a validation precision of 95.2\%. Furthermore, the mannequin remained within the EKF-predicted 3$\sigma$ search region throughout all experiments, while the observation model achieved a median horizontal geolocation error of 1.5~m for detections associated with the mannequin. 

These results demonstrate the feasibility of integrating drift prediction, visual detection, and probabilistic search planning into an autonomous maritime SAR system. However, the experiments were conducted under relatively mild environmental conditions, using a SAR mannequin during daylight operations. Future work will focus on evaluating the system under more challenging weather and illumination conditions, and developing an active inspection procedure to improve target validation and reduce false positives. The integration of autonomous flotation device deployment will also be investigated to extend the system from target localization to direct rescue assistance.

\section*{ACKNOWLEDGMENT}
This work was supported by Den Danske Maritime Fond (2023-053) and the Orient's Fond (2023-11).

\bibliographystyle{IEEEtran}
\bibliography{references}

\vfill\pagebreak

\end{document}